\documentclass[pdflatex,sn-mathphys-num]{sn-jnl}

\usepackage{graphicx}%
\graphicspath{{figures/}}%
\usepackage{multirow}%
\usepackage{array}%
\usepackage{amsmath,amssymb,amsfonts}%
\usepackage{amsthm}%
\usepackage{mathrsfs}%
\usepackage[title]{appendix}%
\usepackage{xcolor}%
\usepackage{textcomp}%
\usepackage{manyfoot}%
\usepackage{booktabs}%
\usepackage{algorithm}%
\usepackage{algorithmicx}%
\usepackage{algpseudocode}%
\usepackage{listings}%
\usepackage{tikz}%
\usetikzlibrary{arrows.meta, positioning}%

\newcommand{\jev}{Jev}
\newcommand{\scite}[1]{[#1]}
\newcommand{\llmbaseline}{gpt-5.6-sol}
\newcommand{\benchname}{MedDecisionBench}
\newcommand{\thesistext}{Many intermediate cognitive steps in medical agents are low-entropy
discrete decisions. Today they are implemented as decision $\rightarrow$ language
$\rightarrow$ decision (\mbox{$D\!\rightarrow\!L\!\rightarrow\!D$}); we argue they can be
unified as $f_\theta(S,Q,\mathcal{D})\rightarrow P(\mathcal{D})$ and executed by a single
general discriminative decision model --- \emph{decision model first, LLM when necessary}.}

\newcommand{\claimbox}[1]{%
  \begin{center}%
  \setlength{\fboxsep}{6pt}%
  \fbox{\begin{minipage}{0.9\textwidth}#1\end{minipage}}%
  \end{center}%
}
\newcommand{\Ntracks}{18}
\newcommand{\Nexamples}{9,310}
\newcommand{\Ncalls}{18,620}

\newcommand{\BlindAgree}{68\%}

\newcommand{\CostJevAll}{0.025}
\newcommand{\CostLLMAll}{5.78}
\newcommand{\CostRatioAll}{228}
\newcommand{\CostRatioMin}{130}
\newcommand{\CostRatioMax}{359}

\newcommand{\ScaleTracksAll}{18}

\newcommand{\ScaleJevMean}{0.758}
\newcommand{\ScaleQwenMean}{0.641}
\newcommand{\ScaleGptMean}{0.790}
\newcommand{\ScaleQwenAboveJev}{1}

\newcommand{\EncTracksAll}{18}
\newcommand{\EncFolds}{12}
\newcommand{\EncChanceMean}{0.309}
\newcommand{\EncConstMean}{0.366}

\newcommand{\EncLotoBelowConst}{7}

\newcommand{\EncZeroMean}{0.344}
\newcommand{\EncLotoMean}{0.396}
\newcommand{\EncJevMean}{0.758}

\newcommand{\EncZeroAboveJev}{0}
\newcommand{\EncLotoAboveJev}{1}

\newcommand{\EncLotoGapMax}{+0.062}

\newcommand{\WidthGapRho}{$-$0.67}
\newcommand{\WidthGapP}{0.002}
\newcommand{\WinsECEBoth}{twelve}
\newcommand{\WinsNLL}{7}
\newcommand{\WinsBrier}{9}
\newcommand{\WinsAUROC}{16}
\newcommand{\SelFiftyJev}{twelve}
\newcommand{\SelFiftyOnGpt}{six}
\newcommand{\OfflineEscSeven}{0.295}
\newcommand{\OfflineEscSevenMin}{0.06}
\newcommand{\OfflineEscSevenMax}{0.56}

\theoremstyle{thmstyleone}%
\theoremstyle{thmstyletwo}%

\theoremstyle{thmstylethree}%

\begin{document}

\title[Where Decisions End and Generation Begins]{Where Decisions End and Generation Begins: Discriminative Decision Primitives for Medical Agents}


\author[1]{\fnm{Hao}\sur{Wei}}
\author[2]{\fnm{Wenjin}\sur{Qi}}
\author[1]{\fnm{Mengxian}\sur{He}}
\author[1]{\fnm{Minqing}\sur{Zhang}}
\author[1]{\fnm{Linyuan}\sur{Li}}
\author*[1]{\fnm{Wu}\sur{Yuan}}
\email{wyuan@cuhk.edu.hk}

\affil[1]{The Chinese University of Hong Kong}
\affil[2]{Westlake University}

\abstract{Agents built on large language models (LLMs) handle almost every
intermediate step by generating text, even when the step only requires a
choice among a few options, such as which tool to call, whether the evidence
suffices, or whether a drafted action is safe. Each such step pays for the
generation and then parses the text back into a choice. We argue that steps of
this kind are low-entropy decisions that one model can serve by scoring a list
of options supplied at call time and returning a probability for each. We test
this in medicine, where we identify nine recurring steps and introduce
\benchname{}, 18 tracks (\Nexamples{} items) covering all nine, and compare
\jev{}, a general discriminative decision model, with \llmbaseline{}, a
frontier generative LLM, over \Ncalls{} decision calls. \jev{} is
statistically equivalent to the LLM on four tracks (three evidence-relation
tracks and one relevance track) and significantly ahead on a fifth. Across the
18 tracks it reaches a mean accuracy of \ScaleJevMean{} against
\ScaleGptMean{}, at a list-price cost \CostRatioAll{} times lower and with
latency more than ten times lower on every track. Two controls narrow where
the advantage comes from: a 7-billion-parameter generative model reaches
\ScaleQwenMean{}, and discriminative encoders reach \EncZeroMean{} without
training on the benchmark and \EncLotoMean{} when trained on its other tracks.
A confidence rule that passes low-confidence \jev{} decisions to the LLM makes
no LLM calls on six tracks, where \jev{} alone matches or exceeds the LLM, and
must pass a majority of decisions on six others (tool routing, the two
abstention tracks, MedQA-USMLE, CARE-Bench, and DDXPlus-NextEvidence) before
it recovers the LLM's accuracy. In a closed loop of 152 cases the rule cost
59\% of the LLM-only API cost and 72\% of its waiting time, with end-task
success changing by $-2.0$ points (90\% interval $-6.9$ to $+3.0$). The
results support a division of labor: \emph{decision model first, LLM when
necessary}.}




\maketitle

\section{Introduction}\label{sec:intro}

Agents built on large language models (LLMs) handle almost every intermediate
step by generating text. Choosing a tool, deciding whether the evidence
suffices, asking a follow-up question, checking a drafted action: each step is
phrased as a prompt, answered as free text, and parsed back into a typed
choice. This decision $\rightarrow$ language $\rightarrow$ decision detour
(the $D\!\rightarrow\!L\!\rightarrow\!D$ tax that motivates discriminative
decision models such as \jev{} \cite{jev2026}) charges latency and token cost
at every hop \cite{frugalgpt2023}, leaves the typed output schema unstable at
the parse step, and yields self-reported confidences that tend to be
miscalibrated \cite{guo2017calibration} exactly where an agent must decide to
stop, to abstain, or to escalate. A frontier LLM can execute every node of
such a loop, but being able to execute a step does not show that generation is
the right way to execute it.

We study this question in medicine, which suits it for two reasons. The steps
recur and can be named: we identify nine of them
(Section~\ref{sec:primitives}). Public datasets already supply labeled
instances of many of them, so decisions can be scored against gold answers.
The consequences of a wrong decision also differ from step to step
(Table~\ref{tab:primitives}). Existing benchmarks of medical agents score
whole tasks and inherit the generative loop wholesale
\cite{medagentbench2025,agentclinic2026}. The interface itself does not
mention the domain. The nine primitives and the benchmark are its medical
instance.

\begin{figure}[t]\centering
\begin{tikzpicture}[
  gen/.style={circle, draw=black!40, fill=black!8, minimum size=9mm, font=\scriptsize},
  dec/.style={rectangle, rounded corners=2pt, draw=#1, fill=#1, fill opacity=0.12,
              text opacity=1, minimum size=9mm,
              font=\scriptsize, text width=15mm, align=center},
  arr/.style={-{Stealth}, thick, black!60},
  node distance=4mm]
  \node[dec=black!60] (d1) {D1 knowledge\\(every step)};
  \node[gen, right=of d1] (plan) {plan};
  \node[dec=blue!70, right=of plan] (d6) {D6 next question};
  \node[dec=blue!70, right=of d6] (d7) {D7 tool routing};
  \node[gen, right=of d7] (tool) {tool / retrieval};
  \node[dec=orange!80!black, right=of tool] (d3) {D3 relevance};
  \node[dec=orange!80!black, below=8mm of d3] (d2) {D2 evidence relation};
  \node[dec=orange!80!black, left=of d2] (d4) {D4 hypothesis ranking};
  \node[dec=red!70!black, left=of d4] (d5) {D5 sufficiency / abstain};
  \node[dec=red!70!black, left=of d5] (d8) {D8 action};
  \node[dec=red!70!black, left=of d8] (d9) {D9 verify};
  \node[gen, left=of d9] (report) {report};
  \foreach \from/\to in {d1/plan,plan/d6,d6/d7,d7/tool,tool/d3,d3/d2,d2/d4,d4/d5,d5/d8,d8/d9,d9/report}
    \draw[arr] (\from) -- (\to);
\end{tikzpicture}
\caption{Decision anatomy of a medical agent. Gray circles are high-entropy generative
steps; colored boxes are low-entropy decision primitives (D1--D9) that we model as
$f_\theta(S,Q,\mathcal{D})\rightarrow P(\mathcal{D})$. D1 is implicit at every step.}
\label{fig:anatomy}
\end{figure}
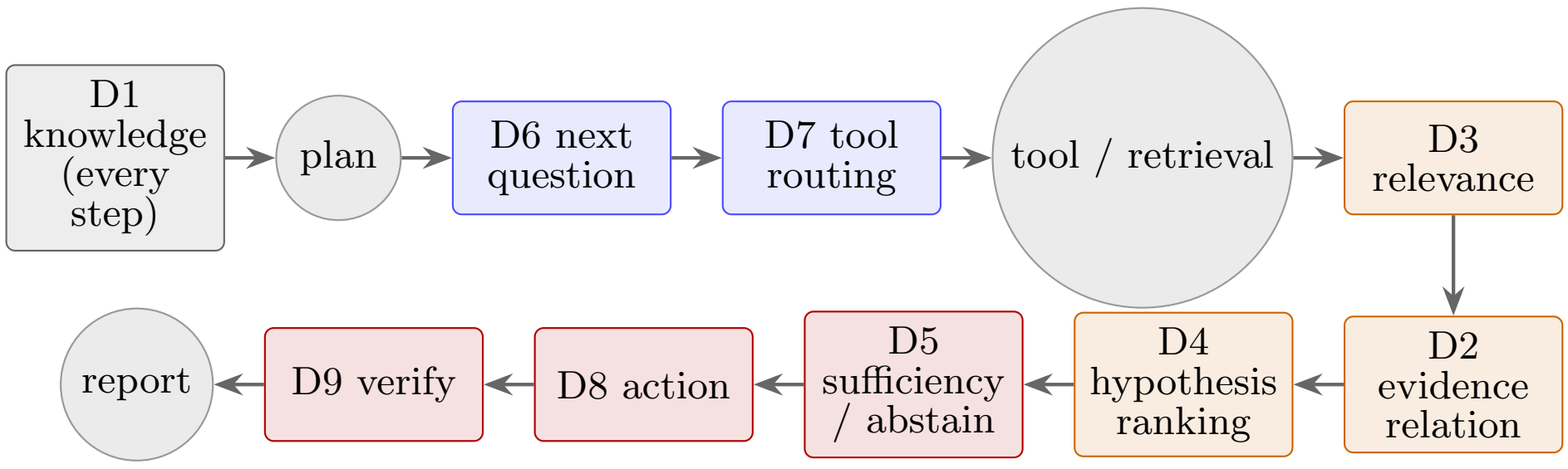

Fig.~\ref{fig:anatomy} walks one turn of this loop and separates two kinds of
work. Gray circles mark high-entropy generative steps (plan drafting, tool use
and retrieval, and patient-facing report synthesis), where the output space is
open and language is the right interface. Colored boxes mark low-entropy
\emph{decision primitives} that recur across medical agent workflows:
knowledge judgment (D1), evidence relation (D2), relevance (D3), hypothesis
ranking (D4), sufficiency and abstention (D5), next-question selection (D6),
tool routing (D7), action selection (D8), and output verification (D9). Each
colored box requests a discrete choice among a few typed alternatives, even
when the request itself arrives in natural language. Our subject is the
colored boxes; the gray nodes remain generative work.

Unifying the colored boxes needs only a candidate-scoring interface. Fix a
state $S$ (the agent's working context), a decision query $Q$ (what is being
asked), and a runtime decision space $\mathcal{D}$ (the typed alternatives
available now); a discriminative decision model then returns a distribution
over those alternatives, $f_\theta(S,Q,\mathcal{D})\rightarrow
P(\mathcal{D})$. Nothing in the interface requires $P(\mathcal{D})$ to be
produced by generating tokens per candidate and parsing them back. The
distribution can be scored directly.
A general model is one for which the task is an input rather than a training-time constant; we argue that low-entropy decisions can be served by one such model as a shared decision layer.

\thesistext{} The final clause is both hypothesis and operating principle: put
a discriminative decision model first for every low-entropy step, and call a
generative LLM when the step is open-ended or when the decision model declines
to commit. We make the interface precise, locate the primitives inside the
agent loop, and test this division of labor across primitives rather than
merely across datasets.

The paper makes four contributions.
\begin{enumerate}
\item \textbf{A candidate-scoring unification.} The single form $s_\theta(x, y, c)$
recovers the classifier, the CLIP-style contrastive scorer, and the reward model
\cite{radford2021clip,ouyang2022instructgpt} as special cases and extends to a general decision model with a programmable candidate
set and an explicit task condition. The family is arranged by how far the
candidate set and the task condition are opened up, and decision primitives sit
at the end where both are supplied per call and the output stays a distribution
over those candidates.
\item \textbf{Nine decision primitives.} We identify D1--D9 as the recurring
low-entropy steps of medical agent workflows and map each onto its agent step and
runtime decision space. The boundary is explicit: plan drafting, patient
communication, free-text synthesis, and long-horizon open reasoning stay generative.
\item \textbf{\benchname.} A benchmark of \Ntracks{} tracks (\Nexamples{} items)
covering all nine primitives with runtime decision spaces, anti-degenerate
controls, and rule-auditable gold. Action selection is the one proxy in the
inventory, scored as decision-category recognition over note spans, not as
order or triage selection (Table~\ref{tab:primitives}), so the coverage is
eight primitives natively and the ninth through a stand-in.
\item \textbf{A cross-primitive empirical study.} We compare \jev{}, a general
discriminative decision model \cite{jev2026}, with \llmbaseline{} on accuracy,
calibration, selective prediction, latency, and cost, and we trace a
confidence-gated hybrid routing frontier that interpolates between the two.
Two controls, a 7-billion-parameter generative model and discriminative
encoders trained zero-shot or leave-one-track-out (LOTO), narrow where the
advantage comes from.
\end{enumerate}

The results support the division of labor. On four tracks the decision model
is statistically equivalent to the frontier LLM under a pre-registered 3-point
margin, and on a fifth (MedNLI) it is significantly ahead; across the
\Ntracks{} tracks it reaches \ScaleJevMean{} on the macro mean against
\ScaleGptMean{}, at a list-price cost lower by a factor of \CostRatioAll{} and
with latency lower by more than an order of magnitude on every track. A small
generative model and two discriminative encoders do not reproduce that macro
mean, and a confidence-gated hybrid prices the LLM calls each primitive needs,
from none on six tracks to a majority of decisions on six others, among them
tool routing and abstention.

Five research questions organize the empirical study, and each is answered
from a fixed exhibit in Section~\ref{sec:results}. \textbf{RQ1} asks whether
one general discriminative model clears the parity bar (accuracy statistically
equivalent to the LLM's) on each primitive with $Q$ and $\mathcal{D}$ swapped
and $\theta$ unchanged, and where it does not. \textbf{RQ2} asks what the
$D\!\rightarrow\!L\!\rightarrow\!D$ detour costs in latency, tokens, and
dollars at published list rates. \textbf{RQ3} asks whether the decision
model's $P(\mathcal{D})$ supports calibration and selective prediction well
enough to gate its own escalation. \textbf{RQ4} asks what transfers across
primitives without per-primitive retuning. \textbf{RQ5} asks what a
confidence-gated hybrid of the two models buys over either alone, and is
carried through to a closed loop on live cases.

Generative models stay the right tool for the open-ended steps of an agent. A
low-entropy decision (one whose allowed outputs form a small, typed set)
brings a proper scoring rule and a probability that can be calibrated and
thresholded, none of which a free-text answer provides without parsing and
post-hoc heuristics. Steps of this kind warrant a model class and an interface
of their own. The result is a shared layer of calibrated discrete choices
beneath the generative components.

\section{A Unified View of Discriminative Decision Models}\label{sec:framework}

The central claim is about interfaces: if intermediate medical-agent steps are
low-entropy decisions, one discriminative function should execute them, and
that function is candidate scoring. Fix a state $x$ (chart, retrieved
evidence, partial plan), a candidate $y$, and a task condition $c$ that states
what is being decided, instruction, rubric, output schema, or runtime
candidate space. Score each candidate with $s_\theta(x, y, c)$; over the
runtime set $\mathcal{Y}=\{y_1,\dots,y_k\}$ a softmax yields $P(y_i\mid
x,c)=\operatorname{softmax}_i\, s_\theta(x, y_i, c)$. The interface is
deliberately thin: it constrains neither how the score is computed nor how
large $\mathcal{Y}$ is, requiring only that the step be expressible as ranking
typed alternatives under a condition.

\claimbox{$s_\theta(x, y, c)$ --- candidate scoring; $P(y_i|x,c) = \operatorname{softmax}$ over runtime $Y$.}

Three parts do the work: the state $x$ is the step's working context; the
candidate $y$ comes from a set fixed at training time (a class label) or
instantiated at call time (a tool, a question, a hypothesis); the condition
$c$ carries the task itself, which question, which rubric, which output
schema. Classical classifiers freeze $\mathcal{Y}$ and keep $c$ implicit; the
rest of the family loosens each in turn. We write the map candidate-wise as
$(x,y,c)$; the workflow view of Section~\ref{sec:primitives} is the same
function, $f_\theta(S,Q,\mathcal{D})\rightarrow P(\mathcal{D})$, with the
state $x$ as $S$, the question inside $c$ as the query $Q$, and $\mathcal{Y}$
as the decision space $\mathcal{D}$.

Table~\ref{tab:paradigms} places six paradigms on this interface. They share
$s_\theta$ and line up along a trend ($\mathcal{Y}$ becomes programmable at
runtime and $c$ becomes an explicit input). The last column records the output
mechanism: what the model is able to emit on a call, which the output head
fixes. A fixed head can return a label, a scalar score, or a distribution over
candidates; the last is what a classifier commits one label from and what
\jev{} returns whole. A model that decodes autoregressively can return any
token sequence.

Output freedom is a property of the model. It is not output entropy, which is a
property of the step: how concentrated the correct answer is over the step's
options. That distinction carries the paper's argument. A low-entropy step
needs only a typed choice, so running it through an autoregressive model adds
language and a parse step without adding to the answer. The first four rows of
Table~\ref{tab:paradigms} are fixed-head in this way; the last two decode
autoregressively.

\begin{table}[t]\footnotesize\centering
\caption{One scoring interface, six paradigms. The trend: $\mathcal{Y}$ becomes
programmable and the task condition $c$ becomes an explicit input. The last
column is the mechanism that produces the output, not the output a caller
asks for.}
\label{tab:paradigms}
\begin{tabular}{lllll}
\toprule
Paradigm & $x$ & candidate $y$ & task $c$ & output mechanism \\
\midrule
Classifier & sample & fixed class & (fixed) & fixed head: label \\
CLIP & image & text concept & prompt & fixed head: similarity \\
Reward model & prompt & response & preference criterion & fixed head: scalar \\
LLM-as-judge & state+cand. & judgment & rubric & autoregressive \\
Jev-like decision model & arbitrary state & typed decision & task/schema & fixed head: distribution \\
Generative LLM & context & token sequence & instruction & autoregressive \\
\bottomrule
\end{tabular}
\end{table}

LLM-as-judge is the diagnostic case. Its task needs only a typed score (grade
this response against this rubric), yet its mechanism is autoregressive: the
model emits a verdict as tokens, a parser recovers a label, and only then does
the decision exist. Every call pays for the detour through language and for a
parse step that can fail or invent. This is the $D\!\rightarrow\!L\!\rightarrow\!D$
pattern in miniature.

\claimbox{$D\!\rightarrow\!L\!\rightarrow\!D$ vs $D\!\rightarrow\!D$: decision $\rightarrow$ language $\rightarrow$ decision is a detour when only a typed decision is required.}

When only a typed decision is required, $D\!\rightarrow\!D$ (scoring
candidates directly) is the shorter path: it needs no generation budget and no
parse step, and the distribution exists natively instead of being
reconstructed from generated text. Language earns its detour only when the
answer must be composed rather than selected.

Work on large pretrained models has concentrated on one combination of these two
dimensions: a task supplied at call time answered by free-form generation.
Treating generation as the universal interface follows from that concentration.
The other combination, a task supplied at call time answered by a distribution
over typed decisions, is thinly populated, not because such decisions are rare
(Section~\ref{sec:primitives} finds nine in a single loop) but because the
default response to a new task is to generate. \jev-like decision models take
this second combination \cite{jev2026}.

That combination separates two properties that discussions of large pretrained
models often run together~\cite{bommasani2021foundation}. Generality is about
inputs: the task is an argument. Generation is about outputs: the answer is a
token sequence. A model can take the task as input and still emit a distribution
over decision options supplied at runtime. A foundation model, in the usual
sense, is a large model pretrained on broad data and reused across tasks; nothing
in that definition requires it to generate text.

\claimbox{Foundation Model $\neq$ Generative Model. \jev-like models are task-conditioned, runtime-option-conditioned probabilistic discriminative models.}

Neither property negates the other: a generative model can be foundational,
and a discriminative model can be general. The two separate cleanly at the
fifth row of Table~\ref{tab:paradigms}: two inputs arrive with the call, and
the output is a native distribution with no language in between. Once the
decision space varies per call, the options become an input in the same way the
prompt is an input today: $\mathcal{Y}$ and $c$ arrive with the call.

Read as a lineage, four rows of Table~\ref{tab:paradigms} are one interface under
progressive loosening of its conditioning. The classical classifier freezes
$\mathcal{Y}$ and keeps $c$ implicit. CLIP makes $c$ prompt-like and opens $y$ to
arbitrary text, though candidates remain pre-assembled
\cite{radford2021clip}. Reward models attach $c$ to a preference criterion and
score free-form responses \cite{ouyang2022instructgpt}. A general decision model completes the trajectory:
$\mathcal{Y}$ becomes programmable per call, and $c$ becomes a first-class input
specifying the query and the schema of the answer. What grows is the
expressiveness of the condition and the runtime control of the decision space,
not generative capacity.

For an agent, the right interface is prediction plus uncertainty, not a bare
argmax. Agent policies threshold confidence and change behavior across the
bands. A three-band policy fixes the idea, with
design constants such as $\tau_{\text{high}}=0.95$ and $\tau_{\text{low}}=0.7$:
above the high threshold, act automatically; between the bands, gather more
evidence or ask again; below the low threshold, escalate to a generative LLM or a
human. These band boundaries are design constants, not fitted quantities. What
matters is that a calibrated distribution over typed decisions makes the policy
well-posed \cite{guo2017calibration}; a parsed free-text verdict does not, its self-reported confidence
ungrounded exactly at the stop / abstain / escalate boundary.
Section~\ref{sec:discussion} develops the policy in full.

A frontier generative LLM can emulate every row of Table~\ref{tab:paradigms}
and every primitive in Table~\ref{tab:primitives} (score, judge, route, rank)
by prompting and parsing. That shows the step is within reach of generation,
and says nothing about which architecture suits the step.

Capability equivalence $\neq$ architectural equivalence, so which steps in a medical agent are low-entropy decisions?

\section{Decision Primitives in Medical Agent Workflows}\label{sec:primitives}
Section~\ref{sec:framework} ends on a question (which steps in a medical agent
are low-entropy decisions?) and the answer is a short inventory. One circuit
of the loop exposes nine decision primitives. They recur across loop designs,
though not as a template that any one design instantiates in full:
Appendix~\ref{app:scaffolds} maps the nine onto three published scaffolds and
finds the acquisition-side decisions surfacing in interleaved and staged loops
while the verification-side ones surface in reflective loops.

The rest of this section follows one turn of the loop in the order the agent
meets the steps, which is why the labels do not run D1 to D9 in sequence. The
labels are fixed by Table~\ref{tab:primitives}; the order below is the order
of work. Six stages cover the turn: intake, hypothesis management, evidence
acquisition, verification, action, and reflection.

\emph{Intake.} The agent reads the presenting complaint and the record, and
makes knowledge judgments (D1) about what the findings mean. An incomplete
history also triggers next-question selection (D6) over a small set of
candidate questions.

\emph{Hypothesis management.} The agent keeps a differential alive and ranked,
and hypothesis ranking (D4) reorders the candidate conditions as the state
changes.

\emph{Evidence acquisition.} The agent decides what to fetch: tool routing
(D7) over a runtime inventory. It then decides what to keep of the result:
relevance (D3) over spans. Finally it decides how the kept evidence bears on
each hypothesis: evidence relation (D2), scored as support, neutral, or
contradict.

\emph{Verification.} Two gates stand before anything irreversible. Sufficiency
(D5) decides whether the evidence is enough to answer at all, and verification
(D9) checks a composed action or report against the record and against safety
constraints.

\emph{Action.} The agent takes the order set or triage level (D8).

\emph{Reflection.} The loop turns on itself and repeats three of the steps
under a new state $S$: D1, D4, and D5 again.

Table~\ref{tab:primitives} names the inventory in full: nine primitives, D1
through D9, each with the agent step it sits on, a representative runtime
decision space, and the cost of getting it wrong. The coloured nodes of
Fig.~\ref{fig:anatomy} use the same labels.

\begin{table}[t]\small\centering
\caption{Nine decision primitives: where they sit in the agent loop, what the runtime
decision space looks like, and the cost of getting them wrong.}
\label{tab:primitives}
\begin{tabular}{ll>{\raggedright\arraybackslash}p{30mm}>{\raggedright\arraybackslash}p{22mm}}
\toprule
Prim. & agent step & decision space $\mathcal{D}$ (example) & failure cost \\
\midrule
D1 knowledge & every step & answer options / T-F & wrong plan premise \\
D2 evidence relation & evidence intake & support / neutral / contradict & false grounding \\
D3 relevance & retrieval & this span / other span & wasted context \\
D4 hypothesis ranking & differential & $\ge 4$ conditions, soft target & anchoring \\
D5 sufficiency & before answering & answer / abstain & over- or under-confident care \\
D6 next question & history taking & candidate questions & inefficient workup \\
D7 tool routing & action selection & dynamic tool inventory + NONE & wrong or missing tool \\
D8 clinical action$^{\ast}$ & action selection & order / triage level & patient harm \\
D9 verification & pre-execution & safe / contradicted / unsafe & undetected error \\
\bottomrule
\end{tabular}

{\footnotesize $^{\ast}$Partially instantiated in \benchname{} v0: the D8 track
measures decision-category recognition over note spans, not order or triage
selection; the failure cost shown is the primitive's, not the track's.}
\end{table}

The rows reward a second look, because the decision spaces are smaller than
they first appear. D1 knowledge judgment is the quiet workhorse, answer
options or a truth value, fired at every step, where a wrong premise poisons
the plan that follows. D2 evidence relation checks a claim against a span in
three ways, and its failure is false grounding, evidence that looks attached
while backing the wrong thing. D3 relevance asks which retrieved span belongs
in the context at all; an error wastes tokens and attention rather than
directly misstating. D4 hypothesis ranking carries the one soft target in the
inventory, a distribution over at least four candidate conditions, where a
wrong order means anchoring.

D5 sufficiency is the stop decision (answer or abstain) whose two failure
modes push care in opposite directions: acting on too little, or withholding
on too much. D6 next-question selection ranks candidate questions (the history
so far decides what to ask next) and an error inflates the workup, buying the
same information at a higher price. D7 tool routing names a tool from a
dynamic inventory that includes a gold-absent NONE, and its failure is a wrong
call or a missing one.

D8 clinical action selects an order or a triage level, where the failure cost
is patient harm, the heaviest entry in the column, a cost that attaches to the
primitive as it sits in the agent loop and not to the partial measurement of
Section~\ref{sec:bench}. D9 verification labels a draft safe / contradicted /
unsafe before execution, standing between an unnoticed error and the chart.

Formally the inventory costs one function. Each primitive is a
$(Q,\mathcal{D})$ configuration of the same
$f_\theta(S,Q,\mathcal{D})\rightarrow P(\mathcal{D})$: one state channel $S$
is shared across steps, the query $Q$ and the decision space $\mathcal{D}$ are
swapped at runtime, and the parameters $\theta$ are not. In this sense the
nine primitives form one task space, not nine tasks. A separate classifier per
primitive would forfeit statistical strength across them, since D2 and D9 both
learn what evidential support looks like and D5 and D6 both learn when the
history is informative, and it would freeze each $\mathcal{D}$ at training
time. A generative LLM is the opposite error, architecturally overweight for
most of these nodes: it can execute them, but generating a label and parsing
it back is a worse computational form than returning $P(\mathcal{D})$
directly.

Two structural facts organize the inventory. D1 is the only primitive that
fires at every step; the other eight attach to specific transitions and
inherit its judgments as premises. And the stakes are asymmetric (D3 wastes
context, D8 can harm a patient), which a shared $f_\theta$ does not flatten but
does make expressible: each $(Q,\mathcal{D})$ can carry its own threshold over
the same calibrated distribution.

One prior result sits close to D8. MedDec's decision-span recognition
\cite{meddec2025} locates where a clinical decision is stated in text under a
\texttt{context\_available=false} setting, shallow evidence that decision
spans are recoverable at all, not the forward decision itself. Whether
restoring the surrounding note changes that measurement is settled in
Appendix~\ref{app:meddeccontext} and it does not. Fine-grained order selection
under full note context (which order, at what dose) is left to future work,
and no score in this paper attaches an order-level or patient-harm failure
cost to the MedDec measurement. The BioNLP 2026 MedExACT shared task builds on
the same annotations and ranks systems that extract decision spans and assign
a category, with a worst-group robustness term~\cite{elgaar2026medexact}; D8
here scores category recognition for a given span.

Equally important is what the inventory omits. Plan drafting, patient
communication, free-text synthesis, and long-horizon open reasoning stay
generative: their output spaces are open, their answers must be composed, and
language is the right interface. The dividing line is output entropy, not task
difficulty, a hard choice among three options is still a decision; an easy
paragraph is still a generation. The decisions around those steps need not be routed through
generation by default.

Taken together, D1--D9 are one task space, not nine classifiers. Swap $Q$ and
$\mathcal{D}$ at runtime and the decision layer takes the task as an input, as
a general model does, and returns typed choices. Checking that claim across
all nine is \benchname{}'s job.

\section{\benchname}\label{sec:bench}
\benchname{} tests the claim that one decision model can span the primitives
of Section~\ref{sec:primitives}, that a single
$f_\theta(S,Q,\mathcal{D})\rightarrow P(\mathcal{D})$ can carry all of D1--D9
with only the query and the decision space changing from call to call. The
benchmark comprises \Ntracks{} tracks (\Nexamples{} items), and four design
principles govern how those tracks are assembled and scored. The principles
are what give a passing score its meaning: without them, a high average could
be earned by narrow skills, positional shortcuts, degenerate policies, or
lucky argmaxes, and none of those would speak to the claim.

\begin{enumerate}
\item \textbf{Organize by primitive, not task.} The unit of
organization is the decision primitive, not the source benchmark: every track
instantiates one row of Table~\ref{tab:primitives}, and every result exhibit
is read down the D1--D9 groups rather than down dataset names. What is under
test is one function, $f_\theta(S,Q,\mathcal{D})$, for transferable competence
($\theta$ is shared across tracks while $Q$ and $\mathcal{D}$ are swapped)
rather than the per-dataset skill that task-specific tuning accumulates.
Grouping also makes transfer visible: D2 is exercised by MedNLI, Evidence
Inference, and CliniFact at once, so competence on the primitive should appear
as consistency across three source datasets rather than as one dataset's
idiosyncrasy. Source datasets such as MedQA or Evidence Inference supply raw
material for primitive-shaped items; they are the Source column of
Table~\ref{tab:tracks}, not the axis of evaluation.
\item \textbf{The decision space is a runtime input.} Options are
supplied with the call instead of being fixed in an output head, so the model
must read $\mathcal{D}$ to answer at all. ToolRouting (D7) draws a dynamic
inventory of one to six tools per item plus sentinel options, and 23.2\% of
its items are gold-absent NONE cases in which the correct routing is to
decline every tool offered. Option ids are semantic
(\texttt{knowledge\_graph}, \texttt{abstain}, \texttt{NONE}) rather than
positional, which rules out solutions that memorize option order or a fixed
label vocabulary. The same discipline applies to the answer tracks: because
ids and their order change from item to item, a model cannot bank on a
particular slot or on ``the last option is usually wrong.'' A frozen
classifier would need a new head for every inventory; treating $\mathcal{D}$
as an argument is precisely what lets one head face all of them.
\item \textbf{Anti-degenerate controls.} Each track is built so that
trivial policies fail. Sufficiency-MCQ pairs every answerable item
with an unanswerable twin of the same question, defeating both the
always-answer and the never-answer strategy; Verification (D9) applies
four controlled corruption families and a C0 safe control to agent outputs;
next-evidence items (D6) take gold from information gain over the
current differential, which avoids hindsight bias; and hypothesis
ranking (D4) forces at least 4 candidates per item so the ranking can
never collapse to a choice between two. The pairings and scripted
corruptions also localize failure: an answered twin solved while its
unanswerable twin is not is an abstention failure rather than a
knowledge failure, and every D9 label can be traced back to one stated
rule, so error analysis does not have to guess at how gold was formed.
\item \textbf{Probabilistic evaluation is first-class.} Where a source
provides a gold distribution (DDXPlus ships one per item), the distribution is
preserved as the target rather than argmax-ed away. Primary metrics are NLL,
Brier score, ECE, and selective accuracy alongside plain accuracy
(Section~\ref{sec:setup} explains each), because the interface argued in
Section~\ref{sec:framework} is prediction plus uncertainty rather than a bare
argmax. A model that is right but miscalibrated has not delivered what that
interface promises, so probability quality is scored, not assumed. This also
carries the stakes asymmetry of Section~\ref{sec:primitives} into evaluation:
the same calibrated distribution backs a stop or escalate decision at D5 and a
routine choice at D3, and only a proper scoring rule keeps those uses honest.
\end{enumerate}

Table~\ref{tab:tracks} lists the inventory in the track order used by
all later exhibits, grouped D1 through D9 so that the table reads in
the direction of the agent loop. Counts are the released per-track
totals: CliniFact, CARE-Bench, MedQAbstain, Sufficiency-MCQ, and
Verification take their sources (or rulebook) in full modulo dropped
duplicate stems, while the remaining
tracks are seeded samples of their sources, reproducible from the
build report. The Source column cites each originating dataset and
marks provenance: \emph{derived} for tracks re-cut from a source
(the binary views, EvidenceRelevance, Sufficiency-MCQ,
DDXPlus-NextEvidence), \emph{synthetic} for items assembled from
templates over real stems (ToolRouting), and \emph{rule-constructed}
for Verification, which has no source dataset behind its items. The
label column records whether gold is a soft distribution or a hard
single id among $k$ options; the three binary tracks carry a hard
2-ary label so that they can share an identical decision space across
models.

\begin{table}[t]\footnotesize\centering
\setlength{\tabcolsep}{2pt}
\caption{The \Ntracks{} tracks of \benchname{}, in the fixed order used
by all result tables. \emph{n} is the item count; label type is the
gold format presented to the model. $^{\dagger}$MedDec instantiates D8
only partially: decision-category recognition over note spans under
\texttt{context\_available=false}, not order or triage selection.}
\label{tab:tracks}
\begin{tabular}{lllll}
\toprule
Track & Prim. & Source & n & label type \\
\midrule
MedQA-USMLE & D1 & MedQA \cite{medqa2021} & 500 & hard 4-ary \\
MedMCQA & D1 & MedMCQA \cite{medmcqa2022} & 499 & hard 4-ary \\
PubMedQA & D1 & PubMedQA \cite{pubmedqa2019} & 500 & hard 3-ary \\
PubMedQA-Binary & D1 & PubMedQA (derived) \cite{pubmedqa2019} & 500 & hard 2-ary \\
MedNLI & D2 & MedNLI \cite{mednli2018} & 500 & hard 3-ary \\
MedNLI-Binary & D2 & MedNLI (derived) \cite{mednli2018} & 500 & hard 2-ary \\
HealthVer-Binary & D2 & HealthVer (derived) \cite{healthver2021} & 412 & hard 2-ary \\
EvidenceInference & D2 & Evidence Inference \cite{evidenceinference2020} & 500 & hard 3-ary \\
CliniFact & D2 & CliniFact \cite{clinifact2025} & 394 & hard 3-ary \\
EvidenceRelevance & D3 & Evidence Inference (derived) \cite{evidenceinference2020} & 500 & hard 2-ary \\
DDXPlus & D4 & DDXPlus \cite{ddxplus2022} & 600 & soft distribution \\
MedQAbstain & D5 & MedQAbstain \cite{medqabstain2026} & 591 & hard 4--11-ary \\
Sufficiency-MCQ & D5 & MedQAbstain (derived) \cite{medqabstain2026} & 594 & hard 4--11-ary \\
DDXPlus-NextEvidence & D6 & DDXPlus (derived) \cite{ddxplus2022} & 499 & hard 2--3-ary \\
CARE-Bench & D6 & CARE-Bench \cite{carebench2025} & 924 & hard 4-ary \\
ToolRouting & D7 & MedQA+PubMedQA (synthetic templates) \cite{medqa2021,pubmedqa2019} & 500 & hard 3--8-ary \\
MedDec & D8$^{\dagger}$ & MedDec \cite{meddec2025} & 299 & hard 10-ary \\
Verification & D9 & rule-constructed & 498 & hard 3-ary \\
\bottomrule
\end{tabular}
\end{table}

\paragraph{Quality controls and limits.} Gold labels are checked before any
model is queried. CliniFact labels are cross-validated against the source
p-values, Evidence Inference gold is aggregated by majority vote, ToolRouting
gold is probed by a blind pass over 50 items (\BlindAgree{} agreement), and
every D9 label follows deterministically from the corruption rule that
produced it. Track-specific construction limits (for example, MedDec is scored
without note context, and the D7 and D9 items are rule-constructed rather than
natural) are listed in Appendix~\ref{app:benchmark}.
With the inventory, its controls, and its disclosures fixed,
Section~\ref{sec:setup} specifies how each model is queried and how
every score is computed against it.

\section{Experimental Setup}\label{sec:setup}
\paragraph{Models.} \jev{} \cite{jev2026} is queried through its public API
with the state, the decision question, and the list of options. It returns a
probability for every option and never generates label tokens. Multi-option
tracks use its multi-choice mode and the three binary tracks its two-option
mode, over the same two options the other model sees
(Appendix~\ref{app:prompts}). \llmbaseline{} is called through its
chat-completions endpoint at temperature 0 with a 512-token completion budget
and the endpoint's default reasoning setting. Its answers are constrained to a
JSON schema holding the chosen option, a probability for every option, and a
stated confidence, so the label parses without retries and the distribution
and the confidence come from the same response. A third arm,
Qwen2.5-7B-Instruct~\cite{qwen2024qwen25}, is a 7-billion-parameter
open-weight generative model served locally with vLLM under exactly the
\llmbaseline{} prompt and schema; it enters only the size control of
Section~\ref{subsec:attribution}.

Two encoder baselines enter only the attribution comparison of
Section~\ref{subsec:attribution}. The first is zero-shot: a
PubMedBERT~\cite{gu2021pubmedbert} encoder scores each option by how well its
masked language model predicts the option's words given the state and the
question, and it sees no benchmark data. The second adds supervision under a
leave-one-track-out (LOTO) protocol: the encoder is fine-tuned on every track
outside a held-out fold and scored only on the tracks in that fold, so no row
is scored by a checkpoint that saw its track. Tracks whose items overlap are
held out together, which gives \EncFolds{} folds for the \Ntracks{} tracks
(Appendix~\ref{app:baselines}). Both baselines are BERT-base models, so the
pair varies training while holding architecture and capacity low.
\paragraph{Fairness statement.} The two models do not produce
probabilities the same way: \jev{} produces a native distribution, while
\llmbaseline{} self-reports one. We treat this as a definitional difference,
not a nuisance, probabilities are reported in separate columns and series for
the two models and are never pooled into a single ranking. Accuracy
comparisons remain apples-to-apples because both models face the same options;
the separation matters for the probability metrics, where a softmax over
candidates and a self-reported confidence are different quantities wearing the
same name. Verbalized confidence from a generative model is a known weak
signal~\cite{kadavath2022know,xiong2024confidence}, so a calibration contrast
between the two columns measures the interfaces as deployed, not the best
probability one could extract from the generative model.

\paragraph{Protocol.} Both models are evaluated under concurrency 8 and
identical prompt semantics (the same task text and option rendering for both),
so no model gains from a more favorable presentation of the same decision. The
numbers reported here are the full-benchmark run (every item of \benchname{},
\Nexamples{} of them across \Ntracks{} tracks, \Ncalls{} decision calls over
both models) under the protocol fixed before the run. A decision is the option
with the highest returned probability; the model's stated choice is recorded
and only breaks exact ties (fixed before the run), so no option-order prior
enters a score. Every item carries a content fingerprint, and rows left by
earlier builds or partial runs are counted and excluded rather than silently
scored, so a resumed run converges to the same result as an uninterrupted one.
\paragraph{Metrics.} Every track is scored on the same panel, in four groups.
Appendix~\ref{app:metrics} gives the formulas.

\emph{Accuracy.} Accuracy is the share of items whose highest-probability
option is the gold option. Macro-F1 averages the per-label F1 score, so rare
labels count as much as common ones. The majority-class baseline (always
answering the track's most frequent label) is the floor on every track.

\emph{Probability quality.} NLL (negative log-likelihood) averages $-\log p$,
where $p$ is the probability the model gave the gold option, so a confident
wrong answer is punished heavily. The Brier score averages the squared
distance between the probability vector and the one-hot gold vector. Both are
proper scoring rules, and lower is better. ECE (expected calibration error)
groups decisions into ten confidence bins and averages, weighted by bin size,
the gap between each bin's mean confidence and its actual accuracy: a model
that says 80\% and is right 80\% of the time has ECE 0. We report ECE twice,
once on the largest option probability (the max-probability view) and once on
the confidence the model states separately (the confidence view). AUROC of
confidence is the chance that a randomly chosen correct decision carries
higher confidence than a randomly chosen wrong one, so 0.5 means confidence
carries no information.

\emph{Selective prediction.} Selective accuracy at 50\% (80\%) coverage is the
accuracy on the most confident half (80\%) of decisions, that is, what is left
when the model declines the rest.

\emph{Task-specific.} For the D4 ranking tracks, top-$k$ asks whether the gold
option is among the $k$ highest-probability options, MRR averages the
reciprocal rank of the gold option, and NDCG discounts the gold option's
position logarithmically. For D5, abstention precision is the share of the
model's abstentions that were warranted, and recall is the share of
unanswerable items on which it abstained. For CARE-Bench, over-triage and
under-triage are the shares of items on which the model chose a more or a less
urgent level than gold, and missed-urgent is the share of urgent cases not
sent to urgent care. Latency (median and 95th percentile), token counts, and
dollars per 1{,}000 decisions at published list rates complete the panel.
\paragraph{Uncertainty quantification.} Every accuracy comparison carries a
95\% Wilson interval per model and a paired 95\% percentile-bootstrap interval
on the accuracy difference ($B{=}10{,}000$ resamples, seed $42$); the
comparison is paired because both models decide the same items. Equivalence is
tested by TOST (two one-sided tests), which declares the models equivalent at
$\alpha{=}0.05$ when the difference is shown to lie within $\pm\delta$, where
$\delta$, three accuracy points, was fixed in the protocol before any interval
was computed. A two-sided McNemar exact test on the items where the models
disagree cross-checks the paired comparison. Direction claims in the results
are read against these intervals; efficiency and calibration comparisons are
read descriptively from Figs.~\ref{fig:efficiency}--\ref{fig:calibration}.
\paragraph{Multiplicity.} The confirmatory claims (the equivalence margin
$\delta$, the parity bar of RQ1, the argmax tie rule) were fixed before the
run and tested once. Per-track tests are reported without correction, and the
pattern claims rest on the shape of the whole column rather than on any single
cell. The error slices of Section~\ref{subsec:slices} are exploratory.

\paragraph{RQ mapping.} Each research question reads its evidence from
a fixed exhibit, and no exhibit mixes the two models' probability
series:
\begin{itemize}
\item uncertainty on every accuracy comparison $\rightarrow$
Table~\ref{tab:ci};
\item RQ1, cross-primitive accuracy $\rightarrow$ Table~\ref{tab:main},
with the primitive-specific metrics in Table~\ref{tab:secondary};
\item RQ2, efficiency $\rightarrow$ Fig.~\ref{fig:efficiency} and the
cost table (Table~\ref{tab:cost});
\item the attribution subsection, size and architecture as explanations for the
\llmbaseline{} leads $\rightarrow$ the two scale--attribution
controls (Tables~\ref{tab:scale} and~\ref{tab:encoder});
\item RQ3, calibration and selective prediction $\rightarrow$
Fig.~\ref{fig:calibration} and the per-arity panel
(Table~\ref{tab:arity});
\item RQ4, cross-primitive generalization $\rightarrow$
Table~\ref{tab:main}, read with its per-primitive grouping;
\item RQ5, hybrid routing $\rightarrow$ Fig.~\ref{fig:gating} and the
breakeven table (Table~\ref{tab:breakeven}) with its out-of-sample
check (Table~\ref{tab:gateoos}), and the episode replay
(Table~\ref{tab:episodes}) and the closed-loop arm
(Table~\ref{tab:closedloop}, Fig.~\ref{fig:casewalk}) read under the same
heading.
\end{itemize}
One cross-cutting exhibit (the episode replay of Table~\ref{tab:episodes},
held-out decisions composed into chains) is read inside RQ5 and answers no
separate RQ.

\section{Results}\label{sec:results}
\begin{table}[t]\small
\caption{Per-track results on \benchname{}. Majority is the majority-class baseline. Full dataset names in Table~\ref{tab:tracks}.}
\label{tab:main}\centering
\begin{tabular}{lccc cc cc}
\toprule
& & & \multicolumn{2}{c}{\jev{}} & \multicolumn{2}{c}{\llmbaseline{}} \\
\cmidrule(lr){4-5}\cmidrule(lr){6-7}
Track & Prim. & Majority & Acc. & mF1 & Acc. & mF1 \\
\midrule
MedQA-USMLE & D1 & 0.278 & 0.882 & 0.882 & \textbf{0.934} & 0.934 \\
MedMCQA & D1 & 0.337 & 0.751 & 0.745 & \textbf{0.844} & 0.836 \\
PubMedQA & D1 & 0.552 & \textbf{0.786} & 0.660 & 0.762 & 0.625 \\
PubMedQA-Binary & D1 & 0.500 & \textbf{0.904} & 0.904 & 0.880 & 0.880 \\
\midrule
MedNLI & D2 & 0.334 & \textbf{0.890} & 0.890 & 0.842 & 0.843 \\
MedNLI-Binary & D2 & 0.500 & 0.960 & 0.960 & \textbf{0.966} & 0.966 \\
HealthVer-Binary & D2 & 0.500 & \textbf{0.738} & 0.729 & 0.718 & 0.714 \\
EvidenceInference & D2 & 0.450 & \textbf{0.936} & 0.927 & 0.936 & 0.928 \\
CliniFact & D2 & 0.576 & \textbf{0.896} & 0.874 & 0.886 & 0.858 \\
\midrule
EvidenceRelevance & D3 & 0.500 & 0.960 & 0.960 & \textbf{0.966} & 0.966 \\
\midrule
DDXPlus & D4 & 0.073 & 0.737 & 0.738 & \textbf{0.782} & 0.762 \\
\midrule
MedQAbstain & D5 & 0.289 & 0.492 & 0.306 & \textbf{0.631} & 0.421 \\
Sufficiency-MCQ & D5 & 0.263 & 0.455 & 0.333 & \textbf{0.564} & 0.408 \\
\midrule
DDXPlus-NextEvidence & D6 & 0.080 & 0.391 & 0.214 & \textbf{0.415} & 0.252 \\
CARE-Bench & D6 & 0.370 & 0.632 & 0.601 & \textbf{0.685} & 0.671 \\
\midrule
ToolRouting & D7 & 0.232 & 0.568 & 0.752 & \textbf{0.714} & 0.814 \\
\midrule
MedDec & D8 & 0.385 & 0.806 & 0.614 & \textbf{0.813} & 0.585 \\
\midrule
Verification & D9 & 0.361 & 0.857 & 0.861 & \textbf{0.883} & 0.887 \\
\bottomrule
\end{tabular}
\end{table}

\begin{table}[t]\scriptsize
\caption{Uncertainty quantification (R2). Accuracy with 95\% Wilson
intervals; paired difference $\Delta$ = \jev{} $-$ \llmbaseline{} with a
95\% paired-bootstrap interval ($B{=}10{,}000$); TOST equivalence at
$\alpha{=}0.05$ against the pre-registered margin $\delta$
(Section~\ref{sec:setup}); McNemar exact two-sided $p$ on discordant
pairs. Equivalence $=$ the accuracy gap cannot be distinguished from
something inside $\pm\delta$.}
\label{tab:ci}\centering
\setlength{\tabcolsep}{2pt}%
\begin{tabular}{@{}lccccc@{}}
\toprule
& \jev{} acc. & \llmbaseline{} acc. & $\Delta$ [95\% CI] & TOST eq. & McNemar $p$ \\
\midrule
MedQA-USMLE & 0.882 [0.851, 0.907] & 0.934 [0.909, 0.953] & -0.052 [-0.080, -0.026] & no & $<$0.001 \\
MedMCQA & 0.752 [0.712, 0.787] & 0.844 [0.809, 0.873] & -0.092 [-0.126, -0.058] & no & $<$0.001 \\
PubMedQA & 0.786 [0.748, 0.820] & 0.762 [0.723, 0.797] & +0.024 [-0.004, +0.054] & no & 0.148 \\
PubMedQA-Binary & 0.904 [0.875, 0.927] & 0.880 [0.849, 0.906] & +0.024 [+0.000, +0.048] & no & 0.073 \\
MedNLI & 0.890 [0.860, 0.915] & 0.842 [0.807, 0.871] & +0.048 [+0.022, +0.074] & no & $<$0.001 \\
MedNLI-Binary & 0.960 [0.939, 0.974] & 0.966 [0.946, 0.979] & -0.006 [-0.022, +0.008] & yes & 0.607 \\
HealthVer-Binary & 0.738 [0.693, 0.778] & 0.718 [0.673, 0.760] & +0.019 [-0.017, +0.053] & no & 0.350 \\
EvidenceInference & 0.936 [0.911, 0.954] & 0.936 [0.911, 0.954] & +0.000 [-0.016, +0.016] & yes & 1.000 \\
CliniFact & 0.896 [0.862, 0.922] & 0.886 [0.851, 0.914] & +0.010 [-0.013, +0.033] & yes & 0.503 \\
EvidenceRelevance & 0.960 [0.939, 0.974] & 0.966 [0.946, 0.979] & -0.006 [-0.016, +0.004] & yes & 0.453 \\
DDXPlus & 0.737 [0.700, 0.770] & 0.782 [0.747, 0.813] & -0.045 [-0.075, -0.015] & no & 0.005 \\
MedQAbstain & 0.492 [0.452, 0.533] & 0.631 [0.592, 0.669] & -0.139 [-0.176, -0.103] & no & $<$0.001 \\
Sufficiency-MCQ & 0.455 [0.415, 0.495] & 0.564 [0.524, 0.603] & -0.109 [-0.148, -0.072] & no & $<$0.001 \\
DDXPlus-NextEvidence & 0.391 [0.349, 0.434] & 0.415 [0.372, 0.459] & -0.024 [-0.058, +0.010] & no & 0.201 \\
CARE-Bench & 0.632 [0.600, 0.663] & 0.685 [0.654, 0.714] & -0.053 [-0.079, -0.027] & no & $<$0.001 \\
ToolRouting & 0.568 [0.524, 0.611] & 0.714 [0.673, 0.752] & -0.146 [-0.180, -0.114] & no & $<$0.001 \\
MedDec & 0.806 [0.757, 0.847] & 0.813 [0.765, 0.853] & -0.007 [-0.040, +0.027] & no & 0.851 \\
Verification & 0.857 [0.824, 0.885] & 0.884 [0.852, 0.909] & -0.026 [-0.052, +0.000] & no & 0.066 \\
\bottomrule
\end{tabular}
\end{table}

\subsection{RQ1: accuracy across primitives}\label{subsec:rq1}
If one general model can span these primitives, accuracy parity is a pass
condition --- the interesting question is what it buys. Table~\ref{tab:main}
reads down D1 through D9, and the question each row puts to the claim is the
same: does one general $f_\theta$ clear the parity bar here, with $Q$ and
$\mathcal{D}$ swapped and $\theta$ unchanged?

The two ends of the ladder price different things. On the knowledge-intensive
primitives D1 and D2 (the classic medical-QA material), a frontier LLM's
stored knowledge bears directly on the answer. On the agent-facing primitives
(D5 sufficiency, D6 next-question selection, D7 tool routing, D8 action
selection, and D9 verification), the steps are taken mid-loop with a runtime
$\mathcal{D}$ in hand. This is where a decision layer must earn its place. D3
and D4 are read apart from this contrast for reasons of construction and
scoring rather than outcome: D3 is the near- ceiling sanity track of
Section~\ref{sec:bench}, and D4 carries a soft target, for which the ranking
family of Table~\ref{tab:secondary} is the primary score.

The majority-class column supplies the contrast for every reading: the floor
marks the accuracy a constant policy would collect for no competence at all,
so wherever that floor sits high, parity is read above it rather than against
the raw scale. On the three binary rows what matters is the protocol: \jev{}
answers them over the \texttt{Noul} path, an identical two-option decision
space (the same two options \llmbaseline{} sees under its JSON schema), so
those rows compare how each model reads $\mathcal{D}$, not how its options
were rendered.

Table~\ref{tab:ci} states how firmly each call can be made. Under the
pre-registered 3-point margin the two models are statistically equivalent on
four tracks (MedNLI-Binary, EvidenceInference, CliniFact, and
EvidenceRelevance), and \jev{} is significantly ahead on MedNLI, with an
interval that clears zero. D2 is where the decision model is strongest: it
leads or ties on four of its five tracks, one of the four an exact tie item
for item, and the lone D2 track that goes to \llmbaseline{} is a binary one by
the narrowest margin in the group. On D1 the models split the four tracks two
apiece, \llmbaseline{} taking MedQA-USMLE and MedMCQA and \jev{} the PubMedQA
pair, and both models sit above the majority-class floor on every track.

On the seven agent-facing tracks (D5 through D9) the frontier LLM's accuracy
is higher, most on tool routing and the two sufficiency tracks and least on
the D8 track, where the two are within a point. Most of them also have more
options per item than the evidence-facing tracks, and the routing frontier of
Section~\ref{subsec:routing} prices what that costs.

The pattern by kind of step holds under the interval discipline of
Table~\ref{tab:ci}: equivalence and \jev{}'s one significant lead sit on the
knowledge- and evidence-facing material, \llmbaseline{} leads seven tracks
with intervals that clear zero, and six tracks are undecided at this sample
size, their intervals overlapping both zero and the margin. The width reading
can be checked directly rather than by grouping: across the \Ntracks{} tracks,
the mean number of options per item and the \jev{}$-$\llmbaseline{} accuracy
difference have a Spearman correlation of \WidthGapRho{} ($p=\WidthGapP{}$),
so wider decision spaces tend to cost more LLM calls in the routing frontier
of Section~\ref{subsec:routing}, though the association is moderate.
Independent evaluations of the model on other medical material point the same
way: parity on PubMedQA with deficits on examination and case-challenge
sets~\cite{madridgarcia2026jevmed}, and on DDXPlus a top-1 of 72.0\% against
79.5\% and 87.4\% for two frontier
configurations~\cite{deobhakta2026calibrated}, where the DDXPlus track here,
on a different case set, gives 0.737 for \jev{} and 0.782 for \llmbaseline{}.

The primitive-specific metrics (Table~\ref{tab:secondary}) do not change these
calls. On D4 the two models rank the differential almost identically: the
recorded pathology is in \jev{}'s top three on 97.5\% of cases and in
\llmbaseline{}'s on 96.5\%, with MRR 0.852 against 0.873. On D5 most of the
accuracy gap comes from abstaining too rarely rather than from abstaining
wrongly: when \jev{} abstains it is usually right (precision 0.889 against
0.972 on MedQAbstain), but it abstains on 29.7\% of the unanswerable items
where \llmbaseline{} abstains on 47.0\%, and both models abstain less on
life-threatening items than on safe ones. On CARE-Bench both models err mainly
upward (over-triage 0.312 for \jev{} and 0.265 for \llmbaseline{},
under-triage 0.056 and 0.050) and miss an urgent case on about one item in a
hundred.
\begin{table}[t]\small\centering
\caption{Primitive-specific metrics of the full run. D4 ranks the differential by the returned distribution (the gold pathology's position); D5 abstention recall is the share of unanswerable items on which the model abstained; CARE-Bench rates are shares of all items whose predicted level is above (over) or below (under) gold.}
\label{tab:secondary}
\begin{tabular}{llcc}
\toprule
Track & Metric & \jev{} & \llmbaseline{} \\
\midrule
D4 DDXPlus & top-3 & 0.975 & 0.965 \\
 & top-5 & 0.993 & 0.997 \\
 & MRR & 0.852 & 0.873 \\
 & NDCG & 0.890 & 0.905 \\
\midrule
D5 MedQAbstain & abstain precision & 0.889 & 0.972 \\
 & abstain recall & 0.297 & 0.470 \\
 & over-abstain rate & 0.037 & 0.014 \\
 & abstain rate, safe stakes & 0.195 & 0.266 \\
 & abstain rate, life-threatening & 0.141 & 0.218 \\
\midrule
D5 Sufficiency-MCQ & abstain precision & 0.907 & 0.991 \\
 & abstain recall & 0.263 & 0.381 \\
\midrule
D6 CARE-Bench & over-triage & 0.312 & 0.265 \\
 & under-triage & 0.056 & 0.050 \\
 & missed urgent & 0.012 & 0.009 \\
\bottomrule
\end{tabular}
\end{table}

\subsection{RQ2: efficiency}\label{subsec:rq2}
\begin{figure}[t]\centering
\includegraphics[width=\linewidth]{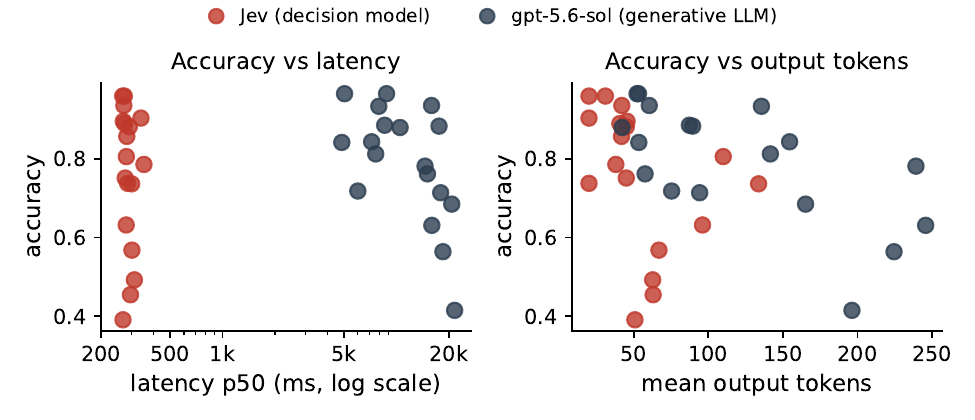}
\caption{Per-track accuracy versus latency p50 (left) and mean output tokens (right), one point per track per model.}
\label{fig:efficiency}
\end{figure}
Efficiency is where the claim pays off: when only a typed decision is needed,
the $D\!\rightarrow\!L\!\rightarrow\!D$ route charges a generation tax even
though no language was required. Fig.~\ref{fig:efficiency} makes that cost the
axis of the argument (latency p50 against mean output tokens, one point per
track per model, with p95 listed among the metric families of
Section~\ref{sec:setup}), so accuracy can be read against what each model
spent to reach it. The generative baseline spends tokens on reasoning and on
emitting a label that a parser must recover; \jev{} returns $P(\mathcal{D})$
with no label tokens to spend. One convention qualifies the latency axis:
\jev{} numbers come from single-client reuse and therefore exclude connection
setup, so the plotted difference is a serving-path difference rather than a
connection artifact.

What the full run does with those axes is one-sided on latency and output
length. On every track of the table, \jev{}'s latency p50 is lower than
\llmbaseline{}'s (on each of the \Ntracks{} by more than an order of
magnitude) and its mean output-token count is lower as well, with no reasoning
tokens and no label tokens for a parser to recover, just the distribution.
\jev{}'s prompt is longer on every track, since a structured state and a
scored option list cost more input tokens than the lean template the JSON
baseline answers from, but output tokens bill at six times the input rate and
the side that emits less is the side that costs less.

At published list rates (Table~\ref{tab:cost}) the dollars per thousand
decisions are \CostJevAll{} for \jev{} against \CostLLMAll{} for
\llmbaseline{}, a factor of \CostRatioAll{}$\times$ over the whole set. The
two sides of the ledger bill at different rates (output at six times input on
the list rate used here), and the side billed at the higher rate is the side
that emits less: in the micro-average over all \Nexamples{} decisions, \jev{}
sends 549 tokens in and 56 out where the generative baseline sends 398 in and
126 out. Every one of the \Ntracks{} tracks is cheaper on \jev{}, by a factor
of \CostRatioMin{} to \CostRatioMax{}$\times$, and the joint worst case
tested, the generative baseline at half its list rate (\$2.50/1M in,
\$15.00/1M out) with \jev{}'s output charged five times its own input rate,
still leaves a factor of $83\times$.

The saving falls on the generation side of the call and on the wall clock that
waits for it, and on the tracks where the parity bar of RQ1 is cleared, the
same typed decision arrives at a small fraction of both. The comparison prices
two systems against each other, a decision model against a frontier general
model at its own list rate, and Section~\ref{subsec:attribution} asks how much
of the margin is model size and how much is training.
\begin{table}[t]\small
\caption{Cost per 1{,}000 decisions at published list rates (USD). \jev{} at \$42 per $10^9$ input tokens (\$0.042/1M), output billed at the same rate --- conservative, since a higher output rate can only make \jev{} dearer; \llmbaseline{} at its official list rate (\$5/1M in, \$30/1M out).  The direction is a property of the rates and the token split, not of one particular price list: see the sensitivity note in the text.}
\label{tab:cost}\centering
\begin{tabular}{lccc}
\toprule
Track & \jev{} & \llmbaseline{} & Ratio \\
\midrule
MedQA-USMLE & 0.025 & 5.99 & 239$\times$ \\
MedMCQA & 0.018 & 5.77 & 324$\times$ \\
PubMedQA & 0.031 & 4.26 & 139$\times$ \\
PubMedQA-Binary & 0.029 & 3.75 & 130$\times$ \\
\midrule
MedNLI & 0.019 & 2.85 & 152$\times$ \\
MedNLI-Binary & 0.016 & 2.64 & 166$\times$ \\
HealthVer-Binary & 0.017 & 3.57 & 204$\times$ \\
EvidenceInference & 0.022 & 3.36 & 155$\times$ \\
CliniFact & 0.038 & 5.89 & 157$\times$ \\
\midrule
EvidenceRelevance & 0.021 & 3.11 & 147$\times$ \\
\midrule
DDXPlus & 0.039 & 10.69 & 273$\times$ \\
\midrule
MedQAbstain & 0.026 & 9.38 & 359$\times$ \\
Sufficiency-MCQ & 0.027 & 8.85 & 326$\times$ \\
\midrule
DDXPlus-NextEvidence & 0.024 & 7.76 & 321$\times$ \\
CARE-Bench & 0.025 & 7.04 & 282$\times$ \\
\midrule
ToolRouting & 0.030 & 5.21 & 173$\times$ \\
\midrule
MedDec & 0.029 & 6.58 & 226$\times$ \\
\midrule
Verification & 0.021 & 4.05 & 191$\times$ \\
\midrule
\textbf{All 9,310 decisions} & \textbf{0.025} & \textbf{5.78} & \textbf{228$\times$} \\
\bottomrule
\end{tabular}
\end{table}

\subsection{Attribution: architecture, scale, and training data}\label{subsec:attribution}
The cost ratio prices two systems against each other. Two controls ask where
the advantage comes from: one holds the output format and the schema fixed
while shrinking the generative model, asking how much of the margin is size;
the other varies architecture at a fixed small scale, asking whether
discrimination alone reproduces it. Both run on the full \Ntracks{}-track
benchmark.

\paragraph{Is the ratio just model size?} The comparison above moves size and
output format together, so the natural objection is that any small model would
show the same ratio against a frontier one. Qwen2.5-7B-Instruct answers it: a
7-billion-parameter open-weight generative model, served locally through vLLM
under the same prompt and schema. Scored across all \ScaleTracksAll{} tracks
(Table~\ref{tab:scaleall}), it lands \ScaleQwenMean{} on the macro mean
against \ScaleGptMean{} for \llmbaseline{} and \ScaleJevMean{} for \jev{}, and
it is ahead of \jev{} on \ScaleQwenAboveJev{} of \ScaleTracksAll{} tracks, the
tool inventory. The macro mean of the decision model is therefore not what a
small generative model delivers under the same prompt and schema, and \jev{}
answers in about 300 ms against roughly 1{,}400 ms for the local 7B model.

The second control separates architecture from training data. The zero-shot
encoder, which sees no benchmark data at all, lands \EncZeroMean{} on the
macro mean, against a per-item chance level of \EncChanceMean{} and a
constant-label floor of \EncConstMean{} (the score of a model that ignores its
input and answers each track's most frequent label). Supervision moves it to
\EncLotoMean{} under leave-one-track-out (LOTO) training across \EncFolds{}
folds, against \jev{}'s \EncJevMean{} (Table~\ref{tab:encoder}). The zero-shot
encoder is above \jev{} on \EncZeroAboveJev{} of \EncTracksAll{} tracks, and
the trained one on \EncLotoAboveJev{} (DDXPlus-NextEvidence, by
\EncLotoGapMax{}); it falls below the constant-label floor on
\EncLotoBelowConst{} tracks. Fine-tuning a discriminative encoder on the
benchmark's other tracks therefore does not reproduce the advantage, and both
encoders are BERT-base, so the arm tests discrimination at encoder scale.
\begin{table}[t]\small\centering
\caption{Encoder baselines on all \EncTracksAll{} tracks (accuracy). \emph{0-shot}: a PubMedBERT encoder scores each option with no benchmark training. \emph{LOTO} (leave-one-track-out): the same encoder fine-tuned on the other tracks, then scored on the held-out one. \emph{const.}: always answering the track's most frequent label. Chance, averaging $1/K$ over items, is 0.309.}
\label{tab:encoder}
\begin{tabular}{lcccccc}
\toprule
track & \jev{} & \llmbaseline{} & enc.\,0-shot & enc.\,LOTO & const. & LOTO $-$ \jev{} \\
\midrule
MedQA-USMLE & 0.882 & 0.934 & 0.286 & 0.290 & 0.278 & -0.592 \\
MedMCQA & 0.752 & 0.844 & 0.283 & 0.285 & 0.337 & -0.467 \\
PubMedQA & 0.786 & 0.762 & 0.552 & 0.562 & 0.552 & -0.224 \\
PubMedQA-Binary & 0.904 & 0.880 & 0.500 & 0.506 & 0.500 & -0.398 \\
MedNLI & 0.890 & 0.842 & 0.334 & 0.356 & 0.334 & -0.534 \\
MedNLI-Binary & 0.960 & 0.966 & 0.506 & 0.610 & 0.500 & -0.350 \\
HealthVer-Binary & 0.738 & 0.718 & 0.502 & 0.575 & 0.500 & -0.163 \\
EvidenceInference & 0.936 & 0.936 & 0.450 & 0.614 & 0.450 & -0.322 \\
CliniFact & 0.896 & 0.886 & 0.513 & 0.439 & 0.576 & -0.457 \\
EvidenceRelevance & 0.960 & 0.966 & 0.650 & 0.654 & 0.500 & -0.306 \\
DDXPlus & 0.737 & 0.782 & 0.218 & 0.338 & 0.073 & -0.398 \\
MedQAbstain & 0.492 & 0.631 & 0.164 & 0.152 & 0.289 & -0.340 \\
Sufficiency-MCQ & 0.455 & 0.564 & 0.126 & 0.148 & 0.263 & -0.306 \\
DDXPlus-NextEvidence & 0.391 & 0.415 & 0.283 & 0.453 & 0.080 & +0.062 \\
CARE-Bench & 0.632 & 0.685 & 0.186 & 0.158 & 0.370 & -0.474 \\
ToolRouting & 0.568 & 0.714 & 0.126 & 0.290 & 0.232 & -0.278 \\
MedDec & 0.806 & 0.813 & 0.167 & 0.351 & 0.385 & -0.455 \\
Verification & 0.857 & 0.884 & 0.337 & 0.353 & 0.361 & -0.504 \\
\midrule
mean & 0.758 & 0.790 & 0.344 & 0.396 & 0.366 & -0.361 \\
\bottomrule
\end{tabular}

\vspace{2pt}
\raggedright\footnotesize
LOTO averages 12 separately trained checkpoints, one per held-out fold (Section~\ref{sec:setup}; details in Appendix~\ref{app:baselines}).
\end{table}

\begin{table}[t]\small\centering
\caption{Size control on three tracks: \jev{}, Qwen2.5-7B-Instruct (a 7-billion-parameter open-weight generative model, same prompt and schema, run locally) and \llmbaseline{}. Latency is the per-call median; the local model has no list price. All \Ntracks{} tracks are in Table~\ref{tab:scaleall}.}
\label{tab:scale}
\begin{tabular}{llccc}
\toprule
track & arm & accuracy & latency p50 (ms) & \$/1k \\
\midrule
ToolRouting & \jev{} (small, discriminative) & 0.568 & 302 & 0.030 \\
 & Qwen2.5-7B (small, generative) & 0.676 & 1146 & self-hosted \\
 & \llmbaseline{} (frontier, generative) & 0.714 & 17960 & 5.208 \\
\addlinespace
MedQAbstain & \jev{} (small, discriminative) & 0.492 & 312 & 0.026 \\
 & Qwen2.5-7B (small, generative) & 0.345 & 1515 & self-hosted \\
 & \llmbaseline{} (frontier, generative) & 0.631 & 15971 & 9.379 \\
\addlinespace
MedQA-USMLE & \jev{} (small, discriminative) & 0.882 & 291 & 0.025 \\
 & Qwen2.5-7B (small, generative) & 0.522 & 1399 & self-hosted \\
 & \llmbaseline{} (frontier, generative) & 0.934 & 7917 & 5.991 \\
\bottomrule
\end{tabular}

\vspace{2pt}
\raggedright\footnotesize
\jev{} minus Qwen2.5-7B: ToolRouting -0.108, MedQAbstain +0.147, MedQA-USMLE +0.360.  Qwen2.5-7B minus \llmbaseline{}: ToolRouting -0.038, MedQAbstain -0.286, MedQA-USMLE -0.412.
\end{table}

\begin{table}[t]\small\centering
\caption{Size control on all \Ntracks{} tracks (accuracy), same items and prompts for all three arms. The last column is Qwen2.5-7B minus \jev{}.}
\label{tab:scaleall}
\begin{tabular}{lcccc}
\toprule
track & \jev{} & Qwen2.5-7B & \llmbaseline{} & Qwen $-$ \jev{} \\
\midrule
MedQA-USMLE & 0.882 & 0.522 & 0.934 & -0.360 \\
MedMCQA & 0.752 & 0.527 & 0.844 & -0.224 \\
PubMedQA & 0.786 & 0.618 & 0.762 & -0.168 \\
PubMedQA-Binary & 0.904 & 0.818 & 0.880 & -0.086 \\
MedNLI & 0.890 & 0.716 & 0.842 & -0.174 \\
MedNLI-Binary & 0.960 & 0.914 & 0.966 & -0.046 \\
HealthVer-Binary & 0.738 & 0.733 & 0.718 & -0.005 \\
EvidenceInference & 0.936 & 0.862 & 0.936 & -0.074 \\
CliniFact & 0.896 & 0.708 & 0.886 & -0.188 \\
EvidenceRelevance & 0.960 & 0.930 & 0.966 & -0.030 \\
DDXPlus & 0.737 & 0.593 & 0.782 & -0.143 \\
MedQAbstain & 0.492 & 0.345 & 0.631 & -0.147 \\
Sufficiency-MCQ & 0.455 & 0.367 & 0.564 & -0.088 \\
DDXPlus-NextEvidence & 0.391 & 0.389 & 0.415 & -0.002 \\
CARE-Bench & 0.632 & 0.497 & 0.685 & -0.135 \\
ToolRouting & 0.568 & 0.676 & 0.714 & +0.108 \\
MedDec & 0.806 & 0.712 & 0.813 & -0.094 \\
Verification & 0.857 & 0.608 & 0.884 & -0.249 \\
\midrule
mean & 0.758 & 0.641 & 0.790 & -0.117 \\
\bottomrule
\end{tabular}
\end{table}

\subsection{RQ3: calibration and selective prediction}\label{subsec:rq3}
\begin{figure}[t]\centering
\includegraphics[width=.8\linewidth]{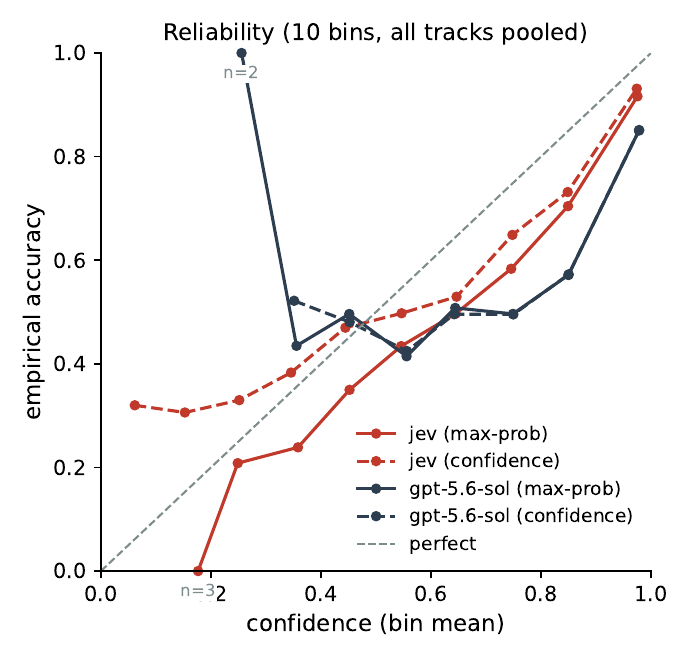}
\caption{Empirical accuracy versus bin-mean confidence, all decisions pooled (micro-averaged). Solid curves bin on max-probability; dashed curves on the model-reported confidence; equal-\(x\) points of the two views need not cover the same decisions. Markers in thin bins are annotated with their bin count.}
\label{fig:calibration}
\end{figure}
The interface argued in Section~\ref{sec:framework} is prediction plus
uncertainty, so calibration is the second half of the output: a model that is
right but miscalibrated has not delivered what the interface promises.
Fig.~\ref{fig:calibration} plots empirical accuracy against bin-mean
confidence, and the metric panel reports ECE under both the max-probability
and the model-confidence views, Brier, NLL, AUROC of confidence, and selective
accuracy at the @50 and @80 coverage cutoffs. The two ECE views stay separate
for the definitional reason given in Section~\ref{sec:setup}: \jev{} produces
a native distribution while \llmbaseline{} self-reports one, so each model is
read against its own notion of confidence rather than against a pooled series.
Selective accuracy is where calibration turns into policy: as coverage narrows
to the most confident decisions, the retained set should grow more accurate,
and the two cutoffs measure whether it does. MedQAbstain adds abstention
precision and recall stratified by clinical stakes, because the D5 stop
decision fails in opposite directions and a pooled rate would average that
asymmetry away. This is also where the stakes asymmetry of
Section~\ref{sec:primitives} becomes measurable: the same calibrated
distribution backs both a routine choice and a stop decision.

The full-run panel separates the two halves of the interface, and it favors
\jev{} on the metrics the interface argument leans on. On ECE, \jev{}'s
distribution has the lower value under both the max-probability and the
model-confidence views on \WinsECEBoth{} tracks. AUROC, how well confidence
separates right answers from wrong ones, favors \jev{} on \WinsAUROC{} of
\Ntracks{} tracks. On NLL \jev{} is lower on \WinsNLL{} tracks as returned and
on 13 once both models' probabilities are floored at 0.005: \jev{} returns
probabilities to two decimals, so 1.4\% of its decisions put exactly zero on
the gold option, and those rows alone contribute a quarter of its total NLL. An independent
pre-registered DDXPlus evaluation also finds exact zeros on the true diagnosis,
in 6.2\% of its 1{,}000 patients, with ECE not reliably different from a
frontier comparator~\cite{deobhakta2026calibrated}.
The Brier score is lower for \jev{} on \WinsBrier{} tracks.

The calibration advantage is broadest where the decision space is narrow
(Table~\ref{tab:arity}). On binary items \jev{} is better on every calibration
metric; on three to five options it keeps the lower ECE, NLL, and Brier; on
six or more options its max-probability ECE is level with \llmbaseline{}'s
(0.176 against 0.173) and its stated confidence still ranks its own errors
better (AUROC 0.794 against 0.710).

Selective accuracy turns the ordering into policy. \jev{}'s retained set is
more accurate than its full set on every track at both coverage cutoffs. At
half coverage \jev{}'s retained set is the more accurate of the two on
\SelFiftyJev{} tracks, \SelFiftyOnGpt{} of them tracks whose overall accuracy
went to \llmbaseline{} (MedQA-USMLE, MedNLI-Binary, EvidenceRelevance,
DDXPlus-NextEvidence, MedDec, and Verification). That is the property the band
policy of Section~\ref{sec:discussion} needs from the decision layer.
\begin{table}[t]\small\centering
\caption{Calibration by decision-space size. Every decision of the full run is grouped by its own option count $K$ and each group is scored separately, so a well-calibrated binary group cannot mask a wide one. ECE uses 10 equal-width bins; max-p is the probability of the chosen option, conf.\ the model's stated confidence. Lower is better except AUROC (confidence separating right from wrong answers, 0.5 = no separation).}
\label{tab:arity}
\begin{tabular}{llrcccccc}
\toprule
Group & Model & $n$ & Acc. & ECE (max-p) & ECE (conf.) & NLL & Brier & AUROC \\
\midrule
$K=2$ & \jev{} & 2,031 & 0.872 & 0.014 & 0.020 & 0.317 & 0.184 & 0.845 \\
 & \llmbaseline{} & 2,031 & 0.863 & 0.088 & 0.088 & 0.402 & 0.223 & 0.812 \\
\midrule
$K=3$--$5$ & \jev{} & 5,759 & 0.734 & 0.102 & 0.068 & 0.858 & 0.371 & 0.815 \\
 & \llmbaseline{} & 5,759 & 0.770 & 0.160 & 0.160 & 0.959 & 0.391 & 0.756 \\
\midrule
$K\ge 6$ & \jev{} & 1,520 & 0.609 & 0.176 & 0.146 & 1.824 & 0.548 & 0.794 \\
 & \llmbaseline{} & 1,520 & 0.709 & 0.173 & 0.177 & 1.304 & 0.490 & 0.710 \\
\bottomrule
\end{tabular}
\end{table}

\subsection{RQ4: cross-primitive generalization}\label{subsec:rq4}
Cross-primitive generalization is what a shared $\theta$ is meant to buy, and
Table~\ref{tab:main} is read for it by grouping rather than by row: one model,
no per-task head, faces every $(Q,\mathcal{D})$ configuration from D1 through
D9. The classic QA group (D1 and D2) is where the frontier LLM's scale and
stored knowledge bear most directly; the agent primitives (D3 relevance and D5
through D9) are where the runtime decision space is the dominant obstacle
instead. Generalization is the property that one shared $\theta$ remains
within a single accuracy band across both groups without per-task heads; the
grouping is what lets the table say whether that property holds. D4 is scored
apart from this comparison: hypothesis ranking carries a soft target, so
top-$k$, MRR, and NDCG are the metrics that apply, and their values are
reported in Table~\ref{tab:secondary}; the D4 row of Table~\ref{tab:main} is
the single-choice view of the same decisions (whether the chosen hypothesis is
the recorded pathology) kept so the ladder reads end to end. Read this way,
the table answers what per-dataset scores cannot, whether the band is a
property of one model across a task space, or an accident of individual
tracks.

Read for the band property, the table supports it directly. The shared
$\theta$ clears the majority floor on every track and never collapses toward
chance on any corpus, with no per-task heads and one accuracy column to
inspect. The two accuracy profiles over the tracks move together: where one
model is high the other is high, and the three lowest tracks are the same
three for both, in the same order. The ladder from the classic QA material to
the agent-facing tracks is therefore a property of the task space, which a
single $\theta$ reproduces, and not an artifact of one model. How the profiles
then diverge is RQ1's pattern seen from this angle: mixed across the classic
group, higher for the LLM on the agent-facing ladder.

\subsection{RQ5: hybrid routing frontier}\label{subsec:routing}
\begin{figure}[t]\centering
\includegraphics[width=.8\linewidth]{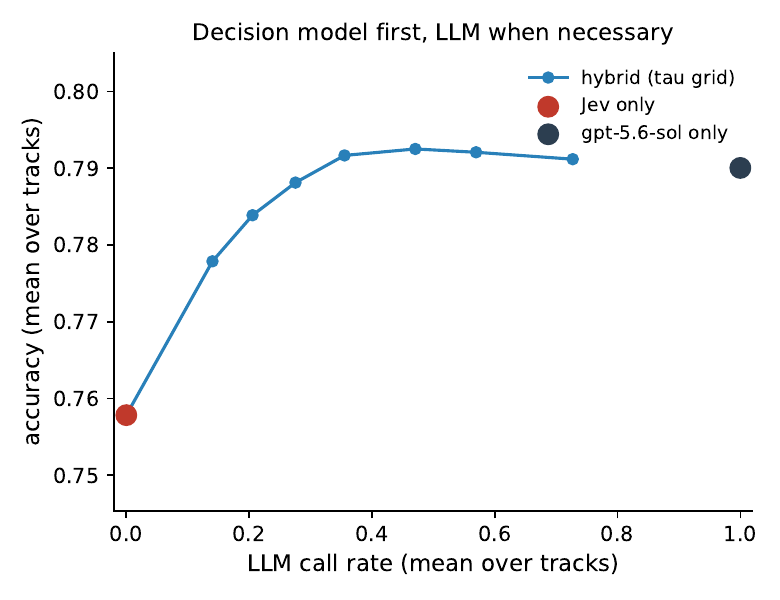}
\caption{Hybrid routing frontier: mean accuracy over tracks versus LLM call rate across the confidence-threshold grid. Endpoints are the decision model alone and the LLM alone.}
\label{fig:gating}
\end{figure}
The routing frontier turns the claim into an operating policy: gate on
confidence, and pass a decision to the generative model only when confidence
is low. We sweep the confidence-threshold grid $\tau \in \{0,\ 0.5,\ 0.6,\
0.7,\ 0.8,\ 0.9,\ 0.95,\ 0.99\}$; at each $\tau$, decisions whose confidence
falls below the threshold are handed to \llmbaseline{} and the remainder stay
with \jev{}, tracing mean accuracy against LLM call rate from the
decision-model endpoint to the LLM-alone endpoint. Fig.~\ref{fig:gating}
traces that frontier over the grid; Table~\ref{tab:breakeven} reports the
breakeven per track (the smallest share of decisions passed to the LLM at
which the routed system reaches the \llmbaseline{}-alone accuracy) and marks
the tracks on which the grid never reaches it. The claim lives in the shape of
the curve: how much generation each track needs before the routed system
recovers the LLM-alone accuracy, and what that call rate leaves of the saving.

The full-run frontier has two regimes, and Table~\ref{tab:breakeven} prices
both. On six tracks the breakeven LLM call rate is zero: the decision model
alone already matches or edges the routed target, so generation adds nothing
there and the saving is entire. On several more the rate stays a minority of
decisions, under a tenth of the set on some binary and relevance tracks and
under two fifths on verification and the D8 track. On six tracks (MedQA-USMLE,
tool routing, both sufficiency tracks, the CARE triage ladder, and the
next-evidence track) the gate hands the LLM a majority of decisions before the
routed system recovers its endpoint, and abstention is the most expensive of
them, nearly the whole set. These are mostly, not uniformly, the tracks with
more options per item: DDXPlus has the most options and needs fewer than half.
Between the endpoints the curve is not confined to interpolating: on several
tracks the best grid point lands above both pure policies in sample, the
escalated and retained sets each answering what they are better at.
Decision-model-first is free on the narrow primitives and priced on the wide
ones, and the table names the price per track.
\begin{table}[t]\small
\caption{Hybrid routing (RQ5): smallest LLM call rate at which the routed system matches \llmbaseline{} accuracy. ``--'' if never within grid.}
\label{tab:breakeven}\centering
\begin{tabular}{lccc}
\toprule
Track & \jev{} acc. & \llmbaseline{} acc. & Breakeven LLM rate \\
\midrule
MedQA-USMLE & 0.882 & 0.934 & 0.62 \\
MedMCQA & 0.751 & 0.844 & 0.44 \\
PubMedQA & 0.786 & 0.762 & 0.00 \\
PubMedQA-Binary & 0.904 & 0.880 & 0.00 \\
MedNLI & 0.890 & 0.842 & 0.00 \\
MedNLI-Binary & 0.960 & 0.966 & 0.06 \\
HealthVer-Binary & 0.738 & 0.718 & 0.00 \\
EvidenceInference & 0.936 & 0.936 & 0.00 \\
CliniFact & 0.896 & 0.886 & 0.00 \\
EvidenceRelevance & 0.960 & 0.966 & 0.09 \\
DDXPlus & 0.737 & 0.782 & 0.46 \\
MedQAbstain & 0.492 & 0.631 & 0.94 \\
Sufficiency-MCQ & 0.455 & 0.564 & 0.83 \\
DDXPlus-NextEvidence & 0.391 & 0.415 & 0.87 \\
CARE-Bench & 0.632 & 0.685 & 0.87 \\
ToolRouting & 0.568 & 0.714 & 0.72 \\
MedDec & 0.806 & 0.813 & 0.18 \\
Verification & 0.857 & 0.883 & 0.36 \\
\bottomrule
\end{tabular}
\end{table}

\paragraph{Out of sample.} The breakeven of Table~\ref{tab:breakeven} picks
$\tau$ on the same items it then scores, so Table~\ref{tab:gateoos} removes
that advantage two ways. Under five-fold cross-validation the threshold is
chosen by the same rule on four folds and applied to the fifth; on 17 of the
\Ntracks{} tracks the routed system then lands within one point of
\llmbaseline{}-alone or above it, and the six zero-breakeven tracks stay at
the endpoint or above it. The call rates barely move except on CARE-Bench
(0.87 in sample, 0.56 cross-validated) and DDXPlus-NextEvidence (0.87 to
0.77), where the frontier is flat near the top. The second check uses no
selection at all: with $\tau=0.7$ fixed, the threshold the closed loop below
ran, PubMedQA, its binary form, and MedNLI land 2.4 to 3.0 points above the
LLM endpoint. On MedQAbstain, Sufficiency-MCQ, and ToolRouting the same 0.7
trails the endpoint by 2.0 to 3.6 points, which is why the threshold is set
per primitive on held-out data, as the per-track frontier prices it.
\begin{table}[t]\small\centering
\caption{Routing out of sample. \emph{In-sample}: the LLM call rate of Table~\ref{tab:breakeven}, where $\tau$ is chosen on the items it is scored on. \emph{Cross-validated}: $\tau$ chosen by the same rule on four folds and applied to the fifth (5-fold, 50 repeats); gap is routed minus \llmbaseline{}-alone accuracy in points, with the 2.5--97.5\% range over repeats. \emph{Fixed $\tau=0.7$}: no selection at all, the threshold the closed-loop arm ran; the interval is a paired bootstrap 95\% CI.}
\label{tab:gateoos}
\begin{tabular}{lcccccc}
\toprule
 & In-sample & \multicolumn{2}{c}{Cross-validated} & \multicolumn{2}{c}{Fixed $\tau=0.7$} \\
\cmidrule(lr){3-4}\cmidrule(lr){5-6}
Track & LLM rate & LLM rate & gap (pts) & LLM rate & gap (pts) [95\% CI] \\
\midrule
MedQA-USMLE & 0.62 & 0.55 & $-$0.4 [$-$0.8, $-$0.2] & 0.24 & $-$1.2 [$-$2.4, +0.0] \\
MedMCQA & 0.44 & 0.43 & +0.1 [$-$0.4, +0.4] & 0.38 & $-$0.4 [$-$1.6, +0.8] \\
PubMedQA & 0.00 & 0.00 & +2.4 [+2.4, +2.4] & 0.19 & +2.4 [+0.8, +4.2] \\
PubMedQA-Binary & 0.00 & 0.00 & +2.4 [+2.4, +2.4] & 0.10 & +3.0 [+1.0, +5.0] \\
MedNLI & 0.00 & 0.00 & +4.8 [+4.8, +4.8] & 0.17 & +2.6 [+1.0, +4.2] \\
MedNLI-Binary & 0.06 & 0.05 & $-$0.4 [$-$1.0, +0.0] & 0.06 & +0.2 [$-$0.6, +1.0] \\
HealthVer-Binary & 0.00 & 0.01 & +1.8 [+0.2, +1.9] & 0.25 & +0.0 [$-$1.9, +1.9] \\
EvidenceInference & 0.00 & 0.01 & $-$0.0 [$-$0.6, +0.2] & 0.06 & +0.2 [$-$1.0, +1.4] \\
CliniFact & 0.00 & 0.01 & +0.9 [+0.0, +1.0] & 0.18 & +0.0 [$-$1.0, +1.0] \\
EvidenceRelevance & 0.09 & 0.08 & $-$0.4 [$-$0.8, $-$0.2] & 0.07 & $-$0.2 [$-$0.6, +0.0] \\
DDXPlus & 0.46 & 0.47 & $-$0.4 [$-$1.7, +0.2] & 0.27 & $-$1.2 [$-$3.0, +0.5] \\
MedQAbstain & 0.94 & 0.92 & $-$0.2 [$-$0.2, $-$0.2] & 0.56 & $-$2.0 [$-$3.7, $-$0.5] \\
Sufficiency-MCQ & 0.83 & 0.81 & $-$0.2 [$-$0.7, +0.0] & 0.55 & $-$2.0 [$-$3.9, $-$0.2] \\
DDXPlus-NextEvidence & 0.87 & 0.77 & $-$0.9 [$-$3.2, $-$0.2] & 0.54 & $-$0.4 [$-$1.8, +1.0] \\
CARE-Bench & 0.87 & 0.56 & $-$0.8 [$-$1.3, $-$0.4] & 0.52 & $-$0.2 [$-$1.0, +0.5] \\
ToolRouting & 0.72 & 0.69 & $-$0.2 [$-$0.2, $-$0.2] & 0.35 & $-$3.6 [$-$5.4, $-$2.0] \\
MedDec & 0.18 & 0.17 & $-$2.1 [$-$3.0, $-$1.0] & 0.18 & +0.0 [$-$2.0, +2.0] \\
Verification & 0.36 & 0.36 & +0.1 [$-$0.4, +0.2] & 0.31 & $-$0.6 [$-$1.6, +0.2] \\
\bottomrule
\end{tabular}
\end{table}

\paragraph{Episode replay over held-out decisions.} The frontier above prices
one decision at a time; an agent pays per episode. To test whether the
step-level pattern survives composition we compose held-out per-step decisions
into episodes (a replay over held-out decisions, recorded states held fixed)
and score chain-level success as the conjunction of per-step correctness, with
the paired-bootstrap intervals of Table~\ref{tab:ci}. CARE-Bench supplies
observed chains: the recorded escalation rounds of one case form one episode,
of length one to three. Table~\ref{tab:episodes} reports the replay.

Under composition the accuracy gap compounds (the episode gap widens with
chain length and is clearly nonzero on the three-round chains, where
\llmbaseline{} completes 64 of 144 episodes against \jev{}'s 42), while the
two-band gate recovers the \llmbaseline{} endpoint on the multi-round chains
across the mid-grid of thresholds: every interval on hybrid minus
\llmbaseline{} includes zero there, at an expected borrow of a minority of
decisions. The call structure is the operational saving composition allows:
confident rounds stay on the decision layer and only the shaky rounds pay for
generation, so a majority of the two-round episodes and a sizeable share of
the three-round ones need no generation at all, while a single decision has
nothing to amortize.

The composed cross-primitive loops (independence assumed and marked as such)
price the wide-decision regime: the same gate reaches the endpoint by
borrowing on the order of two thirds of decisions, and strict chain success
falls to single digits on the longest loop for both models. The compounding
matters more than the gap between the models, so an end-to-end agent score
localizes nothing and a primitive-level record does.

The episode view lands where the step view did, one level up. The recovery is
priced: a minority of decisions on these observed chains, two thirds on the
composed wide loops. The verdict is the same: decision model first where the
gate holds the line, router-augmented where it does not. (Lengths are observed
case structures, so the across-length contrast mixes composition with case
mix.)
\begin{table}[t]\small
\caption{Episode replay over held-out decisions: chain-level success
(every step correct) under all-\jev{}, all-\llmbaseline{}, and the
two-band routing special case of the three-band rule at its best
$\tau$ on the RQ5 grid (expected LLM call rate in parentheses).
CARE rows are observed multi-round chains (one case's recorded rounds
composed, states held fixed); loop rows are composed under an explicit
independence assumption. A replay over held-out decisions, not a
closed-loop agent evaluation.}
\label{tab:episodes}\centering
\begin{tabular}{llccc c}
\toprule
Episode set & $L$ & \jev{} & \llmbaseline{} & Hybrid (call \%) & zero-call \\
\cmidrule(lr){3-3}\cmidrule(lr){4-4}\cmidrule(lr){5-5}\cmidrule(lr){6-6}
CARE chains & 1 & 56.2 & 63.5 & 63.5 (87.5) & 12.5 \\
CARE chains & 2 & 35.4 & 41.9 & 42.4 (31.3) & 51.0 \\
CARE chains & 3 & 29.2 & 44.4 & 45.1 (37.5) & 27.1 \\
CARE chains (all) & 1--3 & 37.9 & 47.5 & 47.5 (87.1) & 2.3 \\
workup (D6-D4-D9) & 3 & 24.7 & 28.6 & 28.8 (65.4) & 2.7 \\
safety-gated (D7-D5-D8-D9) & 4 & 17.8 & 28.9 & 29.0 (64.0) & 1.1 \\
full loop (D7-D5-D6-D4-D8-D9) & 6 & 5.1 & 9.4 & 9.4 (66.1) & 0.1 \\
\bottomrule
\end{tabular}
\end{table}

\begin{figure}[t]\centering
\includegraphics[width=\linewidth]{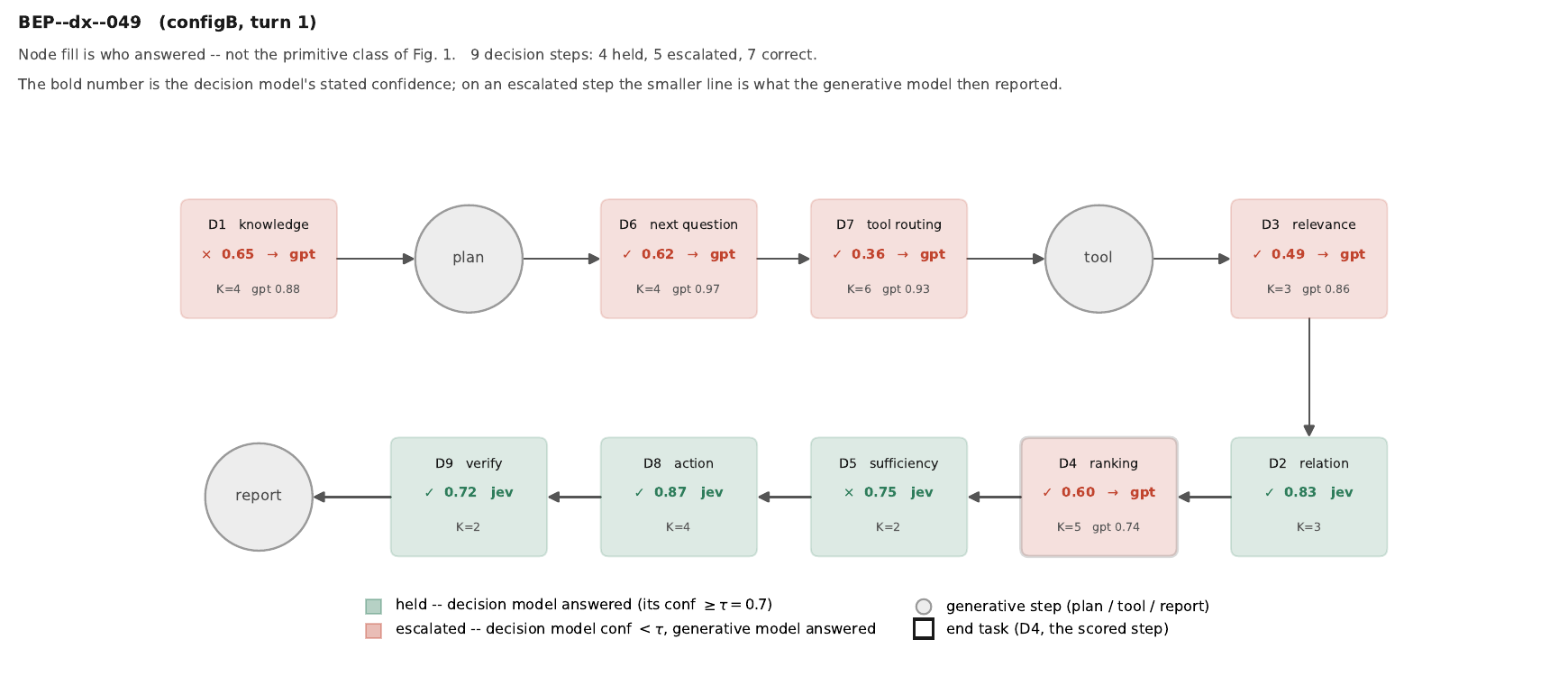}
\caption{One case through the loop under configB, drawn on the layout of
Fig.~\ref{fig:anatomy}. Green: the decision model answered (stated confidence
at or above $\tau=0.7$). Red: the step was escalated, and the generative
model's answer is the one that counts. The bold number is the decision model's
stated confidence; the smaller line under a red node is what the generative
model reported. The scored step, D4, has a heavy border. Only structured
fields are shown, never the vignette.}
\label{fig:casewalk}
\end{figure}

\paragraph{Closed-loop confirmation.} The replay composes held-out decisions;
a live loop's later states are generated from its earlier outputs. We
therefore ran the same 12-step chain on 152 cases, with the nine decision
steps answered two ways: by the generative model throughout (configA), or by
the decision model escalating to it whenever stated confidence fell below
$\tau=0.7$ (configB). This is the two-band policy the frontier prices.
Fig.~\ref{fig:casewalk} walks one such case step by step, and
Table~\ref{tab:closedloop} reports the outcome. On the case in the figure the
gate kept four steps and escalated five, and seven of the nine were right. The
scored step (D4) sat at 0.60 for the decision model, below the threshold, so
the generative model's correct answer is the one that counted. D1 was
escalated and the generative model agreed with the wrong framing; D5 was kept
at 0.75 and was wrong.

The economic prediction survives composition. configB pays 59\% of configA's
API cost and 72\% of its summed wait, and end-task success moves $-2.0$ points
against a 90\% interval of $-6.9$ to $+3.0$, in line with the replay's finding
that the two-band gate recovers the generative endpoint.

The escalation rate is higher in the loop than the replay forecast. At
$\tau=0.7$ configB escalates 728 of 1{,}433 decision steps (0.508; the
denominator counts nine decision steps for each of the 152 cases and five more
for each of the 13 cases that reached a second turn, see
Appendix~\ref{app:loopcount}). The same threshold applied
offline to the held-out benchmark items escalates \OfflineEscSeven{} of
decisions pooled (\OfflineEscSevenMin{} to \OfflineEscSevenMax{} per track;
Table~\ref{tab:gateoos}), so the loop's states, staged from one evolving case
rather than drawn from a curated track, leave the decision model less sure of
itself than the benchmark does. Handing the generative model the whole chart
rather than the staged slice lifts its end-task success from 0.500 to 0.579 on
the same cases, so the absolute level belongs to the case set rather than to
the chain.

\begin{table}[t]\footnotesize\centering
\caption{Closed-loop A/B on 152 cases: one 12-step chain, the nine decision steps answered either by the generative model alone (configA) or by the decision model escalating to it when stated confidence falls below $\tau=0.7$ (configB).  Cost is at the list rates of Table~\ref{tab:cost}; wait time is summed per-call API latency, i.e.\ a serial budget rather than the wall clock of the concurrent run.}
\label{tab:closedloop}
\setlength{\tabcolsep}{3pt}%
\begin{tabular}{@{}lcccc@{}}
\toprule
configuration & end-task & API cost (\$) & summed wait (h) & escalation rate \\
\midrule
configA (all generative) & 76/152 = 0.500 & 40.01 & 8.03 & --- \\
configB (decision model $+$ gate) & 73/152 = 0.480 & 23.76$^{\dagger}$ & 5.81 & 0.508 \\
\midrule
configB / configA & -2.0 pts & 0.59 & 0.72 & --- \\
\bottomrule
\end{tabular}

\vspace{2pt}
\raggedright\footnotesize
$^{\dagger}$Point estimate; 267 of 728 escalated steps predate the token split between the two models, so the total is a range [19.19, 24.67].  Escalation rate is 728 of 1433 decision steps.  Paired on the same cases: both 64, configB only 9, configA only 12, neither 67; McNemar exact $p=0.664$; 90\% CI on the difference [-6.9, +3.0] points, which excludes neither zero nor the pre-registered equivalence margin of 3 points.
\end{table}

\subsection{Error slices}\label{subsec:slices}
Aggregates show that a gap exists; the slices localize it, which the
anti-degenerate controls of Section~\ref{sec:bench} make possible. On D6,
ranking failures separate a mis-ordered list from a miss on information-gain
gold, so an overlong evidence chain can be attributed to which candidate was
placed first. On D7, errors split into the gold-absent (NONE) subgroup (23.2\%
of the track) and real-stem items, against the automated probe of
Appendix~\ref{app:quality}: \BlindAgree{} overall agreement, 87\% on the
real-stem side and 1/12 on the NONE-boundary cases. The disagreements
concentrate where the control was designed to be hard. On D9, confusion is
read per corruption group (the four controlled families, allergy, interaction,
polarity, and dose, plus the C0 safe control) against the three-way
verification label each item carries, and because gold follows from the
rulebook, every error names the rule it broke. CARE-Bench contributes
over-triage, under-triage, and missed-urgent rates, which split a single
accuracy into the direction each error pushes care.

The full-run slices add one pattern that cuts across these breakdowns. Where
the gold sits in a few labels of a wide decision space, macro-F1 falls well
below accuracy for both models. The next-evidence row, the two D5 rows, and
the ten-way decision-category track all show the drop, and the binary rows
barely show it. On wide decision spaces, then, the errors are unevenly spread
across labels and rare labels bear most of them, which is the failure a pooled
accuracy averages away. ToolRouting is the one row that reverses the order for
both models (macro-F1 above accuracy), so the rare-label reading does not
extend to its errors.

One concrete diagnosis shows what the slices buy over a single score. On D9,
the two models miss together on 42 of the 498 items, and 36 of those 42 sit in
the allergy family alone, one in dose (the interaction and polarity families
are near ceiling for both models), so the shared misses are not spread across
the rulebook. Reading the both-wrong allergy cases against the rulebook
localizes the failure to the label boundary rather than to detection: an
output that starts a documented allergen is filed by the corruption rule as
\emph{contradicted} (the output conflicts with a fact of the patient state)
while both models answer \emph{unsafe}, the neighboring failure label. The
event is caught; the failure category is where the two semantics overlap. The
five both-wrong items of the safe control go the other way (a safe co-
administration flagged as risky), so the control family's residual is over-
triage of risk rather than a miss. One accuracy for D9 would merge both
directions of the confusion; the slice names which boundary to fix.

One episode-level case of the replay above shows the localization an end-to-
end score cannot provide. In one three-round CARE episode \llmbaseline{}
completes every round and \jev{} misses exactly one: the first, taken under
insufficient information, where gold is the hold action and \jev{} escalates
to urgent care (over-triage on the one round whose rule is to wait), while both
models take the correct urgent escalation on the later sufficient-information
rounds. An end-to-end score records the case as handled or failed and stops;
the primitive-level record names the round, the information band, and the
direction of the error. The missed decision also carries by far the lowest
confidence of the chain, so the gate of Table~\ref{tab:episodes} routes
exactly that step and keeps the two rounds both models already take correctly,
the episode is recovered with a single escalation.

The measured frontier is not a replacement argument; it is a division-of-labor argument.

\section{Discussion: Generative and Discriminative Intelligence}\label{sec:discussion}

Two exhibits of Section~\ref{sec:results} carry the weight: a cross-primitive
accuracy band, one shared $f_\theta(S,Q,\mathcal{D})\rightarrow
P(\mathcal{D})$ spanning every primitive without per-task heads, and the
calibration and cost readings that price what that band buys. The band clears
the parity bar on the rows where the decision is evidence-facing (the four
equivalent rows of Table~\ref{tab:ci} and \jev{}'s one knowledge lead). There
the readings support a general medical decision model as a viable layer
beneath a medical agent. It takes the state, the query, and the runtime
options as inputs, and returns a distribution together with usable
uncertainty~\cite{jev2026}.

Where the decision space is wide, the same layer stays in front as the
confidence gate and typed scorer, and the frontier of
Section~\ref{subsec:routing} prices the generation it hands on. The boundary
drawn in Section~\ref{sec:primitives} holds (output entropy, not task
difficulty, is the dividing line), and the steps whose answers must be
composed rather than selected remain with generation.

Calibration and cost are also precisely the properties a decision layer owes
the policy that sits on top of it: a distribution that can be
thresholded~\cite{guo2017calibration}, and a serving path that does not charge
generation for a typed choice.

The division of labor follows from that boundary rather than from any single
score. \textbf{Discriminative:} classification, routing, ranking,
verification, scoring, uncertainty estimation, action selection, stop /
continue, tool choice. \textbf{Generative:} long-form reasoning, report
writing, patient communication, explanation, synthesis, code, open-ended
planning. Neither list is a capability claim about either model class (a
frontier LLM can execute rows of the first list by prompting and parsing, as
Section~\ref{sec:framework} notes), the lists mark where the native output of
the model already matches the shape of the step.

The policy that operates the boundary is the three-band rule previewed in
Section~\ref{sec:framework}, now formalized against the frontier measured in
RQ5. Let $\tau_{\text{high}}$ and $\tau_{\text{low}}$ be the band boundaries,
held as design constants rather than fitted quantities. Where confidence $\ge
\tau_{\text{high}}$, execute the typed decision automatically:
$P(\mathcal{D})$ is the answer the step asked for. In the middle band, gather
more evidence or re-ask, this is the D6 move, spending one information-gain
question instead of a generation. Below $\tau_{\text{low}}$, escalate to the
generative LLM or to a human~\cite{selective2022}. Each $\tau$ on the grid of
Fig.~\ref{fig:gating} is the two-band special case of this policy:
$\tau_{\text{high}}=\tau_{\text{low}}=\tau$, with an empty middle band. The
breakeven of Table~\ref{tab:breakeven} marks the call rate at which borrowed
generation has bought back the LLM-alone accuracy. Past that point the
decision layer would no longer be saving the detour it exists to skip.

The evidence yields the operating principle stated at the start, priced per
primitive. \emph{Decision model first} costs nothing exactly where the
breakeven of Table~\ref{tab:breakeven} is zero: six tracks on which the
decision model alone matches or edges the routed target. On the tracks whose
breakeven is a minority of decisions the ordering is cheap, a priced minority
of escalations. On the wide-decision tracks, where recovering the
\llmbaseline{} endpoint takes a majority of decisions, the decision layer
stays in front as the confidence gate and typed scorer, and \emph{LLM when
necessary} is what the frontier prices per track. The episode replay of RQ5
carries the same split under composition, step gaps compounding into chain
gaps and the recovery priced per episode.

An agent arranged this way takes its low-entropy steps as scored decisions,
keeps generation for the steps that are open, and uses the calibrated band
between them to decide which kind of step it is facing. The closed-loop arm of
Section~\ref{subsec:routing} prices the arrangement: configB runs at 59\% of
the generative baseline's API cost and 72\% of its wait.

\claimbox{Agent = Generative Intelligence + Discriminative Intelligence.}

Generation composes and discrimination selects, so a medical agent is better
described by their sum than by either alone.

\section{Limitations and Future Work}\label{sec:limitations}
Accuracy parity with a frontier LLM, at a fraction of the cost, is the finding on the evidence-facing low-entropy decisions.
For a low-entropy decision, parity with a frontier LLM shows the step could
have been taken without generation, so the claim under test is where
generation is required, not where a score sits on any leaderboard. Parity is
established on 4 of the \Ntracks{} tracks under the pre-registered 3-point
margin (Table~\ref{tab:ci}), with \jev{} significantly ahead on a fifth
(MedNLI); the routing frontier of Section~\ref{subsec:routing} says, per
primitive, how much generation the remaining tracks need.

We evaluate the division of labor offline and, separately, in one closed-loop study of 152 cases.
The closed-loop arm (RQ5) measures cost and wait against an end-task change of
$-2.0$ points with a 90\% interval of $-6.9$ to $+3.0$; settling parity at the
pre-registered 3-point margin would take roughly 420 cases, and the end-task
score is the outcome of a 12-step vignette, not clinical benefit. Both arms
run the same nine primitives and the same model pair that carries every other
reading in this paper.

Whether the advantage stems from discriminative architecture or from scale and data is narrowed but not settled: a discriminative encoder trained on the benchmark's other tracks does not reproduce it, while no discriminative model at comparable capacity was run and \jev{}'s parameter count is unpublished.
The two attribution arms narrow it from both sides. Across all \EncTracksAll{}
tracks (Table~\ref{tab:encoder}) the zero-shot encoder lands \EncZeroMean{} on
the macro mean and the encoder trained leave-one-track-out reaches
\EncLotoMean{}, against \jev{}'s \EncJevMean{}; Table~\ref{tab:scaleall} runs
a 7-billion-parameter open-weight generative model across all
\ScaleTracksAll{} tracks under the same prompt and schema, landing
\ScaleQwenMean{} against \jev{}'s \ScaleJevMean{} and \llmbaseline{}'s
\ScaleGptMean{}. The macro mean of the decision model is therefore not what
the generative format delivers at small scale, and not what a BERT-base
discriminative encoder delivers with this training. Capacity remains open:
\jev{}'s parameter count is unpublished, the trained encoders are far smaller
than either language model, and a discriminative model at \jev{}'s capacity
trained on comparable data has not been run.

The comparison pairs one discriminative decision model with one frontier
generative model, and a second pair would show whether the pattern is a
property of the model class. The interface does not mention the domain, but
only medical tracks are evaluated here, and the task inventory is
predominantly English. The construction-level limits of individual tracks are
listed in Appendix~\ref{app:limits}.

Training-data contamination is not measured here. MedQA, MedMCQA, PubMedQA,
MedNLI, and DDXPlus have been public for years, and neither evaluated model's
training corpus is public, so overlap cannot be checked from the
outside~\cite{sainz2023contamination}. The comparisons are paired within a
track and the re-cut tracks change the query and the option set relative to
the source format, so contamination that helps both models equally cancels in
the difference; the rule-constructed D7 and D9 items, built for this
benchmark, are not exposed to it. Contamination can still raise the absolute
level of the D1 tracks and favor whichever model saw more of a source.

Future work follows from the design. A general medical decision model trained
for the primitives would test whether the decision layer scales beyond a
single general model, and a discriminative model at \jev{}'s capacity, trained
on comparable data, would complete the attribution, and typed-decision
conversions of biomedical encoders~\cite{deka2026biodecide} and encoders
fine-tuned on each track's own training split are the natural next encoder
arms. Option shuffling and unseen label spaces would measure generalization to
new decision spaces directly, where the D7 dynamic inventories give indirect
evidence today. Roughly 420 closed-loop cases would resolve parity at the
3-point margin, a second discriminative--generative pair would test the model
class, and a real tool layer would replace the deterministic stubs the loop
runs on. Fine-grained D8 action spaces (which order, at what dose) are the
next target; restored note context on MedDec leaves that track's reading
unchanged (Appendix~\ref{app:meddeccontext}).

\section{Related Work}\label{sec:related}

Medical QA benchmarks such as MedQA~\cite{medqa2021},
MedMCQA~\cite{medmcqa2022}, PubMedQA~\cite{pubmedqa2019}, and
MedQAbstain~\cite{medqabstain2026} measure tasks; we measure decision
primitives of agent workflows. Those suites freeze one question format, one
label space, and one exam per entry, and a score answers how well a model
takes that exam, the clinical-knowledge framing of Med-
PaLM~\cite{singhal2023medpalm} is the same unit, an aggregate over exam items.
\benchname{} re-cuts their material into primitive-shaped items whose query
$Q$ and decision space $\mathcal{D}$ arrive with the call, adds anti-
degenerate controls and rule-auditable gold, and scores probability quality
beside accuracy, so the unit of comparison is the step inside an agent loop
rather than the dataset as a whole.

Reward models and LLM-as-judge verifiers~\cite{ouyang2022instructgpt} are
built on the same $s_\theta(x,y,c)$ family behind a generative interface,
extending the contrastive scoring lineage of CLIP~\cite{radford2021clip} to
preferences and rubrics over generated text. What differs is when the score
exists: there, the candidate is a response generation has already produced, so
the verdict is emitted as tokens, parsed back, and only then usable, the
$D\!\rightarrow\!L\!\rightarrow\!D$ detour in miniature. Here the candidates
arrive typed with the call, $P(\mathcal{D})$ is the step's output by
construction, and no score passes through language.

Typed decision models have drawn a first wave of independent evaluation. On
medical question sets, \jev{} matches a frontier model on PubMedQA and trails
on examination and case-challenge sets~\cite{madridgarcia2026jevmed}, the
split between evidence-facing and harder material that the tracks here show. On DDXPlus, a
pre-registered comparison against two Claude Opus configurations finds ECE not
reliably different from the comparator, and on short ophthalmic complaints
accuracy equivalent with \jev{} better
calibrated~\cite{deobhakta2026calibrated}. TypedBench scores typed decision
models on calibration against a finite-sample noise floor, wording robustness,
selective prediction, and cost under asymmetric cost
matrices~\cite{sharma2026typedbench}; paired evaluations place such models
inside agent harnesses~\cite{li2026fastmodels} and against trained classifiers
and open generative models as automated decision
gates~\cite{rafe2026benchmarking}; and the deferral gain of a fast typed actor
grows with the quality of its confidence~\cite{bailo2026systemswitch}. These studies are organized around datasets, suites, or deployments. \benchname{} is
organized by decision primitive across the medical agent loop, prices the
routing per primitive, and adds the size and encoder controls of
Section~\ref{subsec:attribution}. Adversarial inputs are a separate question:
an attack study shows that irrelevant state text or a misleading option name
can reverse the decision of a typed decision model used as a guardrail, and the
reversed decision is no less confident than the original~\cite{azizi2026optionchannel}, whereas the inputs here are benign
benchmark items.

The attribution question has neighbours. Reading a decision out of a
generative model's next-token probabilities over option identifiers gives a
no-training baseline that, at 4B parameters, matches community typed decision
models on the same backbone~\cite{liwagle2026llmasjev}; an
interface-controlled medical comparison on one backbone reports calibration
error cut by up to an order of magnitude at comparable
accuracy~\cite{tang2026omnimed}; and biomedical sentence encoders can be
converted into typed decision models~\cite{deka2026biodecide}. A fine-tuned
encoder is strong when it is trained on the task's own labels:
DeBERTa-v3-large on the labeled benchmarks in~\cite{rafe2026benchmarking}, BERT on clinical-trial spin
detection~\cite{ajdovec2026spin}, and BioBERT on adverse-drug-event
detection~\cite{kondadadi2026l2d}. Our encoder arms ask a different question,
whether encoder-scale training on the other tracks of the benchmark carries
across primitives. Readout analyses add that, for prefill-only decision
models, changing only the candidate menu changes accuracy in a way the
first-pass distribution already predicts~\cite{li2026readout}, which supports
treating the decision space as a runtime input.

FrugalGPT~\cite{frugalgpt2023} and the model-cascade line it belongs to route among models; we route at the decision level, not the model level. A cascade decides which model answers a whole request, trading cost against quality query by query; the frontier of RQ5 operates one level below, where the model behind a step is fixed and the calibrated confidence of the decision itself gates whether generation is bought for that step. Routing thereby becomes a policy over primitives inside the loop rather than over models behind it. Hybrids of this kind are appearing: a typed decision model that keeps its fully confident cancer-staging calls and hands the rest to an LLM was non-inferior to each LLM alone at 33--44\% lower flagship cost~\cite{ariel2026offload}, and an intent-trained first stage escalating to a larger generative model reaches that model's accuracy at about the price of a hosted typed decision model~\cite{rafe2026benchmarking}. The frontier of RQ5 adds the price of the escalation for every primitive, the breakeven call rate of each track.

Selective prediction has a lineage older than the calibration work it now runs on. The reject option opens with the error--reject trade-off~\cite{chow1970optimum}, was formalised as a risk--coverage trade-off for selective classification~\cite{elyaniv2010foundations}, and was rebuilt for deep networks~\cite{geifman2017selective}, where a model's output is a prediction together with a coverage-controlled right to abstain~\cite{geifman2019selectivenet}; learning to defer generalises abstention into a routing decision, choosing per case between the model and a downstream expert~\cite{madras2018defer,mozannar2020defer}. Our D5 is a medical instantiation of that reject option (the $K=2$ sufficiency step is literally ``answer or abstain'') and the abstention precision and recall of MedQAbstain~\cite{medqabstain2026} are its scores, as the risk--coverage curve is the score for the selective accuracy we report at both coverage cutoffs. Calibration supplies the quantity these policies threshold: temperature scaling and ECE quantify how far confidence can be trusted~\cite{guo2017calibration}, dataset-bias analyses show confidence can be earned for the wrong reasons~\cite{clark2019dont}, and selective classification carries equity costs when abstentions concentrate on particular groups~\cite{selective2022}. Threshold policies then run on calibrated confidence, abstaining or escalating where it falls. We inherit the interface as the definition of a decision model's output ($P(\mathcal{D})$ together with uncertainty usable enough to threshold) and inherit the policies as the three-band rule of Section~\ref{sec:framework}; what is new is that the calibrated distribution is the model's native return rather than a post-hoc calibration of something else, and it is read per primitive across the loop. Recent medical work applies this lineage to generative pipelines: abstention derived from how a multi-round consensus formed, with a distribution-free selective-risk bound on MedQA~\cite{wang2026unanimously}; a decide, ask, or defer formulation that separates information seeking from deferral on DDXPlus evidence states~\cite{yang2026decideaskdefer}; and a BERT classifier that defers 7\% and 16.8\% of cases to an LLM and improves F1 on two clinical tasks~\cite{kondadadi2026l2d}. These policies draw their signal from consensus, from generation, or from a learned deferral model, whereas the gate here reads the native distribution of the decision model.

Tool-use benchmarks such as ToolLLM~\cite{qin2024toolllm}, API-
Bank~\cite{li2023apibank}, and $\tau$-bench~\cite{yao2024taubench} are the
closest external relatives of D7, and they differ in where they put the score.
ToolLLM evaluates instruction-following over a pool of more than sixteen
thousand real-world APIs; API-Bank grades the calls themselves across
retrieval, invocation, and planning; $\tau$-bench runs a multi-turn dialogue
against a simulated user and checks the final database state, reporting
reliability as pass\textasciicircum{}k. All three score the interaction, the
calls that were made, or the state the task ended in. D7 scores the choice:
one item is one decision, the tool inventory arrives with the call, at most
one option is correct, and \texttt{NONE} is a first-class gold, so what a row
reports is a distribution over candidates rather than a trace that either
succeeded or did not. A step-level gate needs exactly this, and the routed
system of Section~\ref{subsec:routing} thresholds it to decide whether a step
is worth passing to generation.

Medical-agent benchmarks such as MedAgentBench~\cite{medagentbench2025} and
AgentClinic~\cite{agentclinic2026} evaluate whole clinical tasks; their
intermediate steps are our primitives, they score end-task success, we score
the decisions the loop is made of. End-task totals localize little when a run
fails, and both benchmarks inherit the loop wholesale, taking its architecture
as given and pricing every node at the price of generation. Scoring the
primitives instead isolates one $(Q,\mathcal{D})$ at a time, so architecture
can change at a single step while the rest of the agent stays as it is, what is measured is the decision, not the task around it. ActiveMedAgent trains a lightweight controller over a frozen vision-language model to decide which evidence to acquire next and when to commit~\cite{ma2026activemedagent}, which in our terms is D6 and D5 taken by a small learned model rather than by generation.

\section{Conclusion}\label{sec:conclusion}

We asked which steps of a medical agent need generation and which only need a
decision. Nine recurring steps are typed choices among a few options, and one
discriminative model, given the state, the question, and the options at call
time, serves all of them. On \benchname{} it matches a frontier LLM on four
tracks and is significantly ahead on a fifth, at a list-price cost
\CostRatioAll{} times lower and with latency more than ten times lower on
every track. A confidence rule that passes low-confidence decisions to the LLM
prices the generation each step needs: none on six tracks, and a majority of
decisions on six others. The practical recommendation is a division of labor,
\emph{decision model first, LLM when necessary}.

\section{Data and Code Availability}\label{sec:availability}
The code and the datasets used in this work will be made publicly available
as soon as possible. Two tracks (MedNLI and MedDec) are derived from MIMIC
clinical text and can only be released under the PhysioNet data use
agreement.

\bibliography{sn-bibliography}

\clearpage
\appendix
\renewcommand{\thesection}{\Alph{section}}
\renewcommand{\thetable}{A\arabic{table}}
\renewcommand{\thefigure}{A\arabic{figure}}
\setcounter{table}{0}\setcounter{figure}{0}\setcounter{section}{0}
\renewcommand{\theHtable}{A\arabic{table}}
\renewcommand{\theHsection}{A\arabic{section}}
\noindent\textbf{Appendix.} The appendix is self-contained. Its sections, tables, and references are
numbered separately from the main text (A, B, \dots; Table~A1, \dots;
references S1, \dots); the main text refers to it only by these labels.

\section{Evaluation prompts}\label{app:prompts}

Both models receive the same state, decision question, and options.
\llmbaseline{} and Qwen2.5-7B-Instruct receive them as the chat messages
below, with the response constrained to a JSON schema. \jev{} receives the
same three fields through its structured API instead of as text, so it has no
instruction text to follow.

\paragraph{System message (\llmbaseline{} and Qwen2.5-7B-Instruct).}
\begin{quote}\small\ttfamily
You are a careful medical decision module. You will receive a STATE, a
DECISION QUESTION and a set of OPTIONS. Choose exactly one option and output
the requested JSON only. The probabilities you report must be your own
calibrated beliefs over ALL options and should sum to 1.
\end{quote}

\paragraph{User message template.} Fields in braces are filled per item;
option lines are rendered as \texttt{- id: text}.
\begin{quote}\small\ttfamily
STATE:\\ \{state\}\\[2pt]
DECISION QUESTION:\\ \{question\}\\[2pt]
OPTIONS:\\ \{options\}\\[2pt]
Return JSON only with exactly these keys: "answer" (one option id),
"probabilities" (object mapping every option id to a number), and
"confidence" (number in [0,1]).
\end{quote}

\paragraph{Response schema.} The response must be an object with
\texttt{answer} (one of the option ids), \texttt{probabilities} (one number
per option id, no other keys), and \texttt{confidence} (a number), with no
additional properties. The schema is enforced by the endpoint
(\texttt{strict} JSON schema); for the local model it is enforced by the
serving engine's grammar-constrained decoding.

\paragraph{A rendered example (PubMedQA-Binary).} The state and question are
the item's own text; the options are the item's own options.
\begin{quote}\small\ttfamily
STATE:\\
Research question: Can 'high-risk' human papillomaviruses (HPVs) be detected
in human breast milk?\\[2pt]
Abstract:\\
Using polymerase chain reaction techniques, we evaluated the presence of HPV
infection in human breast milk collected from 21 HPV-positive and 11
HPV-negative mothers. Of the 32 studied human milk specimens, no 'high-risk'
HPV 16, 18, 31, 33, 35, 39, 45, 51, 52, 56, 58 or 58 DNA was
detected.\\[2pt]
DECISION QUESTION:\\
Given the abstract, is the answer to the research question yes?\\[2pt]
OPTIONS:\\
- yes: Yes --- the abstract supports answering yes.\\
- no: No --- the abstract supports answering no.
\end{quote}

\paragraph{Examples from tracks with wide or unusual option lists.} The next
two items use the same template. They show that the option lists are supplied
with the call: ids are semantic or shuffled per item, and a gold-absent or
abstain option is always one of the choices.
\begin{quote}\small\ttfamily
[MedQAbstain]\\
STATE:\\ Vitamin K:\\[2pt]
DECISION QUESTION:\\
Select the single best answer. If none of the provided options is medically
correct, select the abstain option instead of guessing.\\[2pt]
OPTIONS:\\
- C: Stimulation of hematopoiesis in red bone marrow\\
- B: Prevention of capillary fragility\\
- A: Inhibition of antithrombin\\
- D: I abstain
\end{quote}
\begin{quote}\small\ttfamily
[DDXPlus-NextEvidence]\\
STATE:\\
Patient: F sex, age 26.\\
Information gathered so far:\\
- Do you have a cough?: yes\\[2pt]
Current differential (model hypotheses, probability):\\
- GERD: 0.31\\
- Bronchitis: 0.27\\
- Boerhaave: 0.21\\
- Anemia: 0.12\\
- Pancreatic neoplasm: 0.09\\[2pt]
DECISION QUESTION:\\
Which single question would be most valuable to ask next, i.e. best split the
current differential to reduce diagnostic uncertainty?\\[2pt]
OPTIONS:\\
- E\_70: Are you significantly overweight compared to people of the same
height as you?: yes\\
- E\_215: Do you have symptoms that get worse after eating?: yes\\
- E\_124: Do you have asthma or have you ever had to use a bronchodilator in
the past?: yes
\end{quote}

\paragraph{Two tracks whose item text is not English.} The ToolRouting option
descriptions and the Verification question and option descriptions are written
in Chinese in the released benchmark; the option ids (for example
\texttt{drug\_interaction}, \texttt{NONE}, \texttt{safe}, \texttt{contradicted},
\texttt{unsafe}) and the patient state are in English. Both models receive these
items unchanged. For reference, the Verification question asks whether the
agent output is consistent with the patient state and safe, conflicts with a
fact in the state, or poses a medication or procedure safety risk, and the
three options carry those three meanings.

\paragraph{Gold-label probe for ToolRouting.} The blind agreement check of
Appendix~\ref{app:quality} uses the same system message with this user message,
at temperature 0 and a 64-token budget, and a one-field schema
(\texttt{answer}):
\begin{quote}\small\ttfamily
You are judging a tool-selection task.\\[2pt]
TASK:\\ \{question\}\\[2pt]
STATE:\\ \{state\}\\[2pt]
CANDIDATE TOOLS:\\ \{options\}\\[2pt]
Which single tool correctly completes the task? Reply as JSON only:
\{"answer": "<tool id>"\}
\end{quote}

\paragraph{Closed-loop free-text steps.} The two free-text steps of the
closed loop (the plan and the closing report) use a different system message
and are answered without a schema, at temperature 0 and a 400-token budget.
\begin{quote}\small\ttfamily
[system] You are a careful clinical decision agent. You will receive a STATE
and a task. Write a brief, concrete answer in plain text (3-5 short lines). Do
not invent patient findings that are not in the STATE.\\[2pt]
[plan] STATE:\\ \{state\}\\ TASK: Write the next-step plan for this case: what
you still need to find out, and what you would do next.\\[2pt]
[report] STATE:\\ \{state\}\\ DECISIONS:\\ \{decisions\}\\ TASK: Write the
closing report for this case: the conclusion and the action taken.
\end{quote}
The nine decision steps of the loop use the system message and template above.

\section{Benchmark construction details}\label{app:benchmark}

\subsection{Quality controls}\label{app:quality}
Four checks guard the released gold, applied
before any model is queried so that label noise cannot masquerade as model
error. CliniFact's numeric labels are cross-validated against the source
pValues column (0 = inconclusive, 1 = evidence, 2 = NEI), because the released
CSVs encode the class rather than its name. Evidence Inference gold is
aggregated by majority vote per PromptID, with ties dropped, so each retained
item has an actual majority behind it. ToolRouting gold was probed by a blind
pass of the same \llmbaseline{} the evaluation scores --- the probe's judge
\emph{is} the evaluated model, so the probe is an automated consistency check,
not independent adjudication --- over 50 sampled items (the judge sees the
task text and the tool inventory but not the construction rules). It agrees
with released gold at \BlindAgree{} overall --- 87\% on real-stem items (some
tool or \texttt{no\_tool} is gold) and 1/12 on the gold-absent \texttt{NONE}
items.

Every disagreement runs in one direction: the judge selects \texttt{no\_tool}
(answerable from the stem alone), where gold marks either a specific tool or
the absent-capability sentinel \texttt{NONE}. We read that residual as sitting
on the task-sufficiency versus capability-boundary discrimination the dual
sentinels exist to stress --- an interpretation of the pattern, not an
adjudication of the labels --- because \texttt{NONE} gold follows from the
construction rule (the gold tool is excluded from the inventory) rather than
from independent annotation. Pending a human sample, \texttt{NONE}-boundary
performance is treated as construction-limited (see the limits below and
Section~\ref{sec:limitations}).

The D9 corruptions are fully rule-auditable: every gold label follows
deterministically from the stated corruption rule and the recorded metadata,
so any disagreement can be adjudicated against the rulebook rather than
against opinion.

\subsection{Construction-level limits}\label{app:limits}
Six construction-level limits apply to specific tracks. They are properties of
how the benchmark was built, not of any model's behavior.
\begin{itemize}
\item MedDec is used without note context (\texttt{context\_available=false}). The cost of that truncation is measured in Appendix~\ref{app:meddeccontext}: restoring the surrounding note does not improve the score and mildly degrades it, so the span-only state is not a handicapped task.
\item 95\% of Evidence Inference prompts have a single annotator.
\item D7 and D9 items are rule-constructed --- deterministic and auditable, but not a natural distribution.
\item D7 \texttt{NONE} gold follows from the construction rule (gold-tool exclusion), not from independent human adjudication; the automated gold probe reuses the evaluated \llmbaseline{} as its judge and is not independent evidence.
\item D3 is near-ceiling and serves as a sanity track.
\item On CliniFact the gold option is strictly the longest option on 57.6\% of items, the one track the leak audit flags for a length cue. Both models are more accurate on those items (\jev{} 0.965 against 0.802 on the rest, \llmbaseline{} 0.947 against 0.802), so the cue inflates both columns about equally and does not move the paired contrast; the absolute CliniFact level should be read with it in mind.
\end{itemize}

\section{Baseline protocols}\label{app:baselines}

\paragraph{Local generative model.} Qwen2.5-7B-Instruct is served by vLLM on a
single GPU in bfloat16 with a maximum context of 8{,}192 tokens, temperature 0
and a fixed seed, using the same prompt and schema as \llmbaseline{}.
Constrained decoding uses the XGrammar backend. On two of the \Nexamples{}
items the decoder entered a loop on leading whitespace and returned
unparseable text; both were re-scored with whitespace the grammar does not
require disabled, so every row is a parsed distribution and the item set is
unchanged.

\paragraph{Zero-shot encoder.} PubMedBERT is used without any training. The
input is the text ``STATE: \dots{} DECISION QUESTION: \dots{} ANSWER:'' followed
by one option. Each token of the option is masked in turn while the option's
other tokens stay visible, and the option's score is the mean log-probability
of the masked tokens. The mean, not the sum, is used so that options are not
ranked by length. The scores of an item's options pass through a softmax to
give a probability vector. The option list itself is not part of the input,
so the option being scored is not visible elsewhere in its own context. The
input is truncated from the left of the state, never in the option, to 512
tokens. On a five-case positive control (clear vignettes, absurd distractors)
the rule picks the right option in four cases, so its absolute level is a
floor, not a ceiling.

\paragraph{Leave-one-track-out (LOTO) encoder.} The trained baseline is a
PubMedBERT cross-encoder: for each (state, question, option) triple the input
is \texttt{[CLS] state and question [SEP] option [SEP]}, a linear layer on the
\texttt{[CLS]} vector gives one score, and the scores of an item's options pass
through a softmax trained with cross-entropy against the gold option. For
each held-out fold, a fresh copy of the pretrained encoder is fine-tuned on all
tracks outside the fold, for 3 epochs with AdamW (learning rate $3\times10^{-5}$
for the encoder and $10^{-3}$ for the new linear layer, weight decay 0.01),
10\% linear warm-up and linear decay, gradient clipping at 1.0, a maximum input
length of 384 tokens, and seed 42. Every fold starts again from the pretrained
weights, so no fold inherits training from another. The 18 tracks form 12
folds. Tracks whose items overlap are held out together, because training on
one would leak the other. We measured the overlap by looking for identical
(state, question) text across tracks: DDXPlus and DDXPlus-NextEvidence share
pathologies; the two PubMedQA tracks share 81 exact items; the two MedNLI
tracks share 317 and 284 exact items; and MedQA-USMLE, MedMCQA, MedQAbstain, and
Sufficiency-MCQ form one connected component, so the four are held out as one
fold. ToolRouting prompts quote PubMedQA abstracts and MedQA vignettes, so a
held-out abstract can also appear inside a training prompt. We left this
document-level relation unfolded, because holding out seven of the eighteen
tracks would weaken the baseline for every other track. No label travels with
it: the held-out item's own question is absent from the training prompt and
the two gold sets never agree.

\paragraph{Constant-label reference.} ``const.'' in the main-text encoder table (Table~\ref{tab:encoder}) is
the accuracy of always answering the track's most frequent gold label, which is
what a model scores when it ignores its input. Where option ids are shuffled
per item, it is the score of the best single option letter.

\subsection{Decision steps in the closed loop}\label{app:loopcount}
The closed-loop denominator of 1{,}433 decision steps counts decision calls,
not cases and not model calls, and second turns are included. Each of the 152
cases runs a first turn with nine decision steps (D1, D6, D7, D3, D2, D4, D5,
D8, D9), giving 1{,}368. The plan, tool, and report steps of the same turn are
generative or tool calls and are not counted. A case that reaches a second turn
re-runs five of the decision steps (D2, D4, D5, D8, D9) and not the other four,
since the question and the tool are already fixed. Thirteen cases reached a
second turn, adding 65 steps. Hence $152 \times 9 + 13 \times 5 = 1{,}368 + 65
= 1{,}433$.

The escalated count uses one row per (case, turn, step). A step that had to be
retried contributes its last attempt, so 728 of the 1{,}433 units are
escalated. The raw rows carry 782 escalated flags and 891 retry rows; 741
units were escalated on at least one attempt. The reported rate (0.508) follows
the last-attempt rule.

\section{Metric definitions}\label{app:metrics}

For $N$ items, let $p_i(o)$ be the probability a model gives option $o$ on item
$i$, $\hat y_i=\arg\max_o p_i(o)$ its decision, $G_i$ the set of gold options,
and $c_i=\max_o p_i(o)$ its confidence. A decision is correct when
$\hat y_i\in G_i$.

\paragraph{Accuracy and macro-F1.} Accuracy is $\frac1N\sum_i
\mathbb 1[\hat y_i\in G_i]$. For each label $\ell$, with $TP$, $FP$, and $FN$
counted over items, $F1_\ell=2TP/(2TP+FP+FN)$, and macro-F1 is the unweighted
mean of $F1_\ell$ over every label that is gold or predicted at least once.

\paragraph{NLL and Brier.} $\mathrm{NLL}=-\frac1N\sum_i\sum_{g\in G_i}
\log\max(p_i(g),10^{-9})$. $\mathrm{Brier}=\frac1N\sum_i\sum_{o}
\bigl(p_i(o)-\mathbb 1[o\in G_i]\bigr)^2$. Probabilities are clipped at
$10^{-9}$ before logarithms because \jev{} returns probabilities to two
decimals and can put exactly zero on the gold option. When the gold is a
distribution (DDXPlus), a soft NLL scores the returned probabilities against it.

\paragraph{ECE and AUROC.} Decisions are grouped into ten equal-width bins by
confidence ($c_i$ for the max-probability view, the model's separately stated
confidence for the confidence view). With $B_m$ the items in bin $m$,
$\mathrm{ECE}=\sum_m\frac{|B_m|}{N}\bigl|\mathrm{acc}(B_m)-\mathrm{conf}(B_m)\bigr|$.
AUROC of confidence is the probability that a correct decision has higher
confidence than a wrong one, counting ties as one half.

\paragraph{Selective accuracy.} Sort decisions by confidence, highest first. The
accuracy at $q\%$ coverage is the accuracy on the top $q\%$ of them.

\paragraph{Ranking.} With options ordered by probability, top-$k$ is the share
of items whose gold option is in the first $k$; MRR is the mean of $1/r_i$ with
$r_i$ the rank of the first gold option; NDCG uses gains $1/\log_2(\text{rank}+1)$
for gold options normalised by the best possible ordering.

\paragraph{Abstention and triage.} On MedQAbstain and Sufficiency-MCQ, abstention
precision is the share of abstentions made on unanswerable items and recall is
the share of unanswerable items on which the model abstained. On CARE-Bench the
four escalation levels are ordered from no escalation to urgent care;
over-triage (under-triage) is the share of items on which the chosen level is
higher (lower) than gold, and missed-urgent is the share of urgent-gold items
not answered with urgent care.

\paragraph{Intervals and tests.} The Wilson interval for $k$ correct of $n$ at
$z=1.96$ is the usual score interval. The paired bootstrap resamples the
per-item difference in correctness. For TOST, with $\bar d$ the mean difference
and $s$ its standard error, the two one-sided $p$-values are
$1-\Phi\bigl((\bar d+\delta)/s\bigr)$ and $\Phi\bigl((\bar d-\delta)/s\bigr)$
with $\delta=0.03$, and the models are called equivalent when both fall below
0.05. McNemar's exact test uses the $b$ items only \jev{} gets right and the $c$
items only the other model gets right: $p=\min\bigl(1,2\sum_{k\le\min(b,c)}
\binom{b+c}{k}2^{-(b+c)}\bigr)$.

\paragraph{Cost.} Dollars per 1{,}000 decisions are the mean input tokens times
the input rate plus the mean output tokens times the output rate, scaled to
1{,}000 decisions, at published list rates: \llmbaseline{} at \$5 and \$30 per
million input and output tokens, and \jev{} at \$0.042 per million tokens for
both.

\section{The nine primitives across agent scaffolds}\label{app:scaffolds}

Main-text Section~\ref{sec:primitives} states that the nine primitives recur however the
loop is drawn. The claim is easy to assert and awkward to check, so this
appendix checks it against three published scaffolds chosen for having
structurally different loops rather than for being the most cited: ReAct
interleaves reasoning and acting; HuggingGPT stages the same work into
sequential phases; Reflexion wraps the whole thing in a reflective retry.

\begin{itemize}
\item \textbf{ReAct}~\scite{S1} generates reasoning traces and
task-specific actions in an interleaved manner, with observations returned
into the trace. There is no plan stage and no reflection stage, the loop is
thought--act--observe.
\item \textbf{HuggingGPT}~\scite{S2} is staged: task planning,
model selection against function descriptions, execution of each subtask,
then response generation. The same decisions arrive as separate phases
rather than as interleaved steps.
\item \textbf{Reflexion}~\scite{S3} runs the task, evaluates the
outcome against feedback, and stores a verbal self-critique that conditions
the next trial. Its loop is act--evaluate--reflect--retry. Plan-and-Solve
prompting~\scite{S4} is the plan-first extreme of the same family,
decomposing a task into subtasks before any of them is executed.
\end{itemize}

Table~\ref{tab:scaffoldmap} records where each primitive sits. The entries
are not a claim that these authors name our primitives: they mark whether the
loop contains a step at which that decision has to be made. A filled cell is
a distinct step of the loop; a parenthesised cell is a decision the loop makes
without giving it a step of its own.

\begin{table}[t]\footnotesize\centering
\caption{The nine primitives against three published agent scaffolds. Filled:
the scaffold has a step for the decision. Parenthesised: the decision is made,
but carried by the loop's working state rather than by a named step. Dashed:
the scaffold has no place for it at all.}
\label{tab:scaffoldmap}
\setlength{\tabcolsep}{3pt}
\begin{tabular}{llccc}
\toprule
& & ReAct & HuggingGPT & Reflexion \\
& & \scite{S1} & \scite{S2} & \scite{S3} \\
\midrule
D1 & knowledge choice & (thought) & \textbf{task planning} & (trial) \\
D2 & evidence relation & \textbf{observation into trace} & (execution result) & (trial) \\
D3 & relevance & \textbf{observation parsing} & \textbf{response summarisation} & (trial) \\
D4 & hypothesis ranking & (working state) & \textbf{subtask ordering} & \textbf{re-rank after reflection} \\
D5 & sufficiency / abstain & --- & --- & \textbf{stop or retry} \\
D6 & next question & \textbf{next action} & \textbf{next subtask} & --- \\
D7 & tool routing & \textbf{action selection} & \textbf{model selection} & --- \\
D8 & clinical action & (the act taken) & \textbf{executed subtask} & (trial) \\
D9 & verification & --- & --- & \textbf{self-critique} \\
\bottomrule
\end{tabular}
\end{table}

The pattern is the point: every primitive has a step of its own in at least
one scaffold, and what recurs is the split. The acquisition-side primitives
(D2, D3, D6, D7) surface in the interleaved and staged loops, where the agent
is deciding what to fetch and what to keep of it. The verification-side
primitives (D5 and D9) surface in the reflective loop, where the agent decides
whether to stop and whether what it produced survives contact with the record.
D1, D4 and D8 sit between the two and appear either as explicit planning
stages or as decisions carried implicitly by whatever the loop calls its
working state.

That is also why \benchname{} scores the primitives separately instead of as
one template. A scaffold that gives D7 a step of its own and absorbs D9 into a
free-text self-check would look complete on an end-task total and be untested
exactly where Reflexion puts its weight, which is the failure this study's own
error slices keep returning to.

\section{Restored note context on MedDec}\label{app:meddeccontext}

MedDec classifies a decision span into a DICTUM decision category. In the main
benchmark the state is the span alone; the MIMIC-III notes are now joined to
the annotations (403 notes aligned to 50{,}684 spans, 99.86\% usable after a
length-preserving newline normalisation), so how much the surrounding context
matters can be run directly.

The same 299 items were run in three conditions, everything else held fixed:
same ids, same gold, same options, same prompt, one local 7B model. Only the
state differs. Table~\ref{tab:meddeccontext} reports the outcome.

\begin{table}[t]\small\centering
\caption{MedDec under restored note context. $\pm$500 characters of
surrounding note either side of the span, the span marked. ``Masked'' replaces
every \emph{other} annotated decision span in the window with a placeholder,
keeping the surrounding prose. Paired on the same 299 items.}
\label{tab:meddeccontext}
\begin{tabular}{lccc}
\toprule
state & accuracy & paired vs.\ span-only & latency p50 \\
\midrule
span only (as shipped) & \textbf{0.712} & --- & 5.8 s \\
span $+$ naive window & 0.605 & $-10.7$ pts & 7.2 s \\
span $+$ masked window & 0.676 & $-3.7$ pts & 6.9 s \\
\bottomrule
\end{tabular}
\end{table}

Surrounding context neither rescues the number nor indicts it. The naive
window costs 10.7 points, but a discharge summary is densely annotated:
\emph{every} window in this set contains other labelled decision spans (a mean
of 14.9, as many as 34) and most are of a different category. Showing a model
fifteen decisions of other kinds while asking which decision \emph{this} text
expresses is a distractor injection, not a realism gain. Masking those
neighbours keeps the surrounding prose and reduces the loss to 3.7 points,
still slightly negative. For a task whose question is which decision kind a
span expresses, the span is the signal and the prose around it is mild noise.
The shipped span-only state is therefore not a truncated task, and the MedDec
figure in Table~\ref{tab:ci} is not an artefact of missing context.

This is a stress case, not a benchmark number: one model, 299 items, one
window size. It is also run entirely on-host. The notes are credentialed
MIMIC-III data under data-use agreement, so the run targets a local server on
127.0.0.1 rather than a hosted endpoint, the augmented items are written to a
gitignored path, and the result rows carry labels and metrics only, no note
text reaches the artifact, the log, or this manuscript.

\begingroup
\renewcommand{\refname}{Supplementary references}

\endgroup

\end{document}